%% file: main_arxiv.tex
\documentclass[10pt]{article} 
\usepackage[preprint]{tmlr}

\input{math_commands.tex}

\usepackage{hyperref}
\hypersetup{
  colorlinks=true,
  linkcolor={black!60!blue},   
  citecolor={black!60!blue},   
  urlcolor={black!60!blue},    
}
\usepackage{url}
\usepackage{graphicx}
\usepackage{xcolor} 
\usepackage{enumitem}
\usepackage{array}
\usepackage{booktabs}
\usepackage{amsmath}
\usepackage{amssymb}
\usepackage{multirow}
\usepackage{placeins} 
\usepackage{etoc} 
\usepackage{tikz}
\usetikzlibrary{positioning,arrows.meta,fit,backgrounds}
\usepackage{pgfplots}
\pgfplotsset{compat=1.18}

\title{Deconstructing Time-Series Foundation Model: From Architecture to Attribution}

\author{Gerardo Pastrana$^{1}$, Anoushka Vyas$^{1}$, Sina Khoshfetrat Pakazad$^{1}$, Henrik Ohlsson$^{1}$ \\
{\normalfont\small $^{1}$C3 AI} \\
{\normalfont\small\itshape \{gerardo.pastrana, anoushka.vyas, sina.pakazad, henrik.ohlsson\}@c3.ai}}

\def\month{MM}  
\def\year{YYYY} 
\def\openreview{\url{https://openreview.net/forum?id=XXXX}} 

\begin{document}

\maketitle

\input{sections/00_abstract.tex}
\input{sections/01_introduction.tex}
\input{sections/02_related_work.tex}
\input{sections/03_architecture.tex}
\input{sections/04_ablation_design.tex}

\input{sections/05_experiments.tex}

\input{sections/06_conclusion.tex}

\bibliography{main}
\bibliographystyle{tmlr}
\newpage
\appendix
\input{appendix/appendix.tex}

\end{document}

%% file: math_commands.tex
\usepackage{amsmath,amsfonts,bm}

\def\eqref#1{equation~\ref{#1}}
\def\Eqref#1{Equation~\ref{#1}}

\def\1{\bm{1}}

\DeclareMathAlphabet{\mathsfit}{\encodingdefault}{\sfdefault}{m}{sl}
\SetMathAlphabet{\mathsfit}{bold}{\encodingdefault}{\sfdefault}{bx}{n}



%% file: sections/00_abstract.tex
\begin{abstract}
Recent time series foundation models introduce many design changes simultaneously and are evaluated predominantly on forecasting, which obscures which design components contribute to their performance and on which tasks. This work investigates how the tokenizer, the Transformer block with its position encoding, the attention support across channels, the pretraining objective, and the synthetic data generator affect a simple patch Transformer pretrained under a single recipe. These design components are varied progressively under a fixed compute budget. Each model is evaluated as a zero-shot forecaster and, with its encoder frozen, on classification, anomaly detection, and long horizon forecasting. The results show that the design components that shape the frozen embeddings differ from those that shape zero-shot forecasting. Some convolutional tokenizers and a latent prediction term in the style of I-JEPA improve classification and anomaly detection but increase the zero-shot error, the position encoding mainly affects zero-shot forecasting and depends on the tokenizer, and factored attention across channels and the alternative synthetic generators change the scores only marginally. These findings indicate that the benefit of a design component depends on the task for which the model is used.
\end{abstract}

%% file: sections/01_introduction.tex
\section{Introduction}
\begin{figure}[t]
  \centering
  \includegraphics[width=\textwidth]{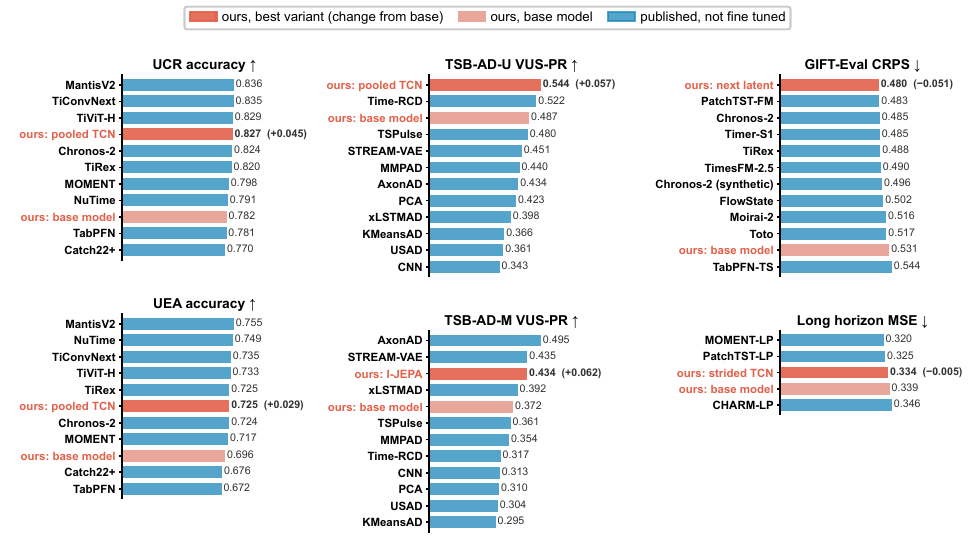}
\caption{The base model and the best variant of the study on each benchmark, against published results obtained without fine tuning (Appendix~\ref{app:baselines}); parentheses give the best variant's change from the base model. The best variant differs by benchmark and is selected on test data, so it is an optimistic estimate. Baselines follow \citet{wen2026revisiting} on GIFT-Eval and \citet{feofanov2026mantisv2} for classification.}
  \label{fig:best}
\end{figure}
Time series foundation models enable zero-shot forecasting across domains, and their representations transfer to classification and anomaly detection. Yet which of their design choices drive this performance remains poorly understood \citep{wen2026revisiting}. Recent models take markedly different approaches. TimesFM \citep{timesfm} forecasts zero-shot with a patched Transformer \citep{vaswani2017attention} decoder, Chronos \citep{chronos} quantizes values into a discrete vocabulary and trains a language model over the resulting tokens, MOMENT \citep{moment} learns general purpose representations with a masked encoder, and Moirai \citep{moirai} forecasts across arbitrary numbers of variates and sampling frequencies. 

A second generation of time series foundation models, including Toto \citep{toto,toto2}, TiRex \citep{auer2025tirex,tirex2}, and Chronos-2 \citep{chronos2}, has further improved benchmark performance. However, isolating the contributions of individual design choices remains challenging, as these models often introduce multiple architectural and methodological changes simultaneously. For example, Chronos-2 replaces the value vocabulary of Chronos with patch embeddings, substitutes the language modeling objective with quantile regression, introduces group attention to capture dependencies across series, and incorporates a new synthetic multivariate training corpus. Similarly, TiRex combines a recurrent xLSTM \citep{beck2024xlstm} backbone, departing from the Transformer architectures common among its contemporaries, with a new masking strategy. Both papers report ablations, but these cover only some of the changes and are evaluated only on forecasting. Chronos-2 varies model size, the use of real training data, and context length, and compares forecasts with and without group attention, while TiRex varies its masking scheme, data augmentations, and recurrent block. The remaining changes are introduced together, which makes it difficult to disentangle their effects and interactions. This challenge is further compounded by differences in training data, optimization procedures, and evaluation protocols across studies, limiting the interpretability of direct comparisons.

Recognizing this limitation, \citeauthor{wen2026revisiting} adopt a systematic approach to architecture and training design, examining individual choices in isolation to better understand their contributions. They demonstrate that a conventional patch Transformer, when trained with a carefully designed and tuned recipe, can achieve performance competitive with Chronos-2, TiRex, and other recent models on GIFT-Eval \citep{gifteval}. Their findings challenge the extent to which recent benchmark improvements can be attributed to architectural innovations alone, highlighting the potentially substantial role of training data and methodology.

Beyond the difficulty of attributing performance gains, the other key individual design choices underlying these models remain insufficiently studied and motivated. Fundamental decisions, such as input tokenization, pretraining objectives, channel independence versus joint modeling, and backbone building blocks, introduce a large experimental design space that is costly to explore systematically, particularly at foundation model scale. Consequently, existing studies understandably focus on a limited subset of these choices, often evaluating them within training recipes specific to one model and on a single task family, most commonly forecasting. Channel independence illustrates this. PatchTST \citep{nie2023patchtst} showed its benefits for supervised forecasting, but its implications for foundation model pretraining and for downstream tasks beyond forecasting have received comparatively limited systematic investigation. As a result, important questions remain regarding the relative contributions of these design choices, their interactions, and the extent with which their benefits generalize across tasks.

Building on the systematic methodology of \citeauthor{wen2026revisiting}, we extend their controlled experimental approach along two complementary dimensions. First, we broaden the scope of design choices under investigation, covering not only training methodology but also fundamental architectural decisions. Second, rather than focusing primarily on forecasting performance, we investigate how these choices influence the quality and transferability of learned representations across common downstream tasks. Specifically, we study five design decisions, namely the input tokenizer, the Transformer block and its position encoding, the attention support across channels, the pretraining objective, and the synthetic data generator.

To enable controlled comparisons, we adopt the patch Transformer and data pipeline of \citeauthor{wen2026revisiting} as our base model, a simple architecture that is nevertheless competitive across our benchmarks. Crossing every alternative of every decision is infeasible when each configuration requires pretraining its own encoder, so we vary the decisions progressively, and later decisions are studied in a model that already carries choices from earlier ones. Some decisions bring other changes with them, for example the modern block of recent language models replaces the normalization, feed forward layer, and position encoding at once and mixing channels requires multivariate batches, and we state these changes and report parameter counts rather than force the models to the same size. Unlike evaluations focused primarily on the forecasting capabilities of pretrained models, our framework evaluates their utility as general purpose representation learners. Each variant is pretrained independently, after which its encoder is frozen and evaluated using lightweight readouts on classification, anomaly detection, and long horizon forecasting, and its quantile head is evaluated on zero-shot forecasting. This unified protocol lets us examine not only the relative importance of individual design decisions, but also whether their benefits transfer across downstream tasks.

Our contributions are as follows.
\begin{itemize}[leftmargin=1.4em,itemsep=1pt,topsep=2pt]
    \item \textbf{A progressive study of five design decisions.} Starting from a common base model, we construct variants of the tokenizer, the block and position encoding, the attention support, the objective, and the synthetic generator under a fixed compute budget, and we state every change that a decision brings with it.

    \item \textbf{A uniform evaluation across four task families.} Each variant is pretrained once and evaluated with the same readouts and metrics on UCR and UEA classification, TSB-AD anomaly detection, long horizon forecasting, and GIFT-Eval zero-shot forecasting, with a threshold for each comparison that accounts for both the finite size of the benchmarks and the variation between seeds. Against published results obtained without fine tuning, the best variant on each benchmark ranks first on TSB-AD-U and GIFT-Eval CRPS, third on TSB-AD-M and long horizon MSE, fourth on UCR, and fifth on UEA(Figure~\ref{fig:best}).

    \item \textbf{Evidence that the effect of a design decision depends on the task.} Some convolutional tokenizers and a latent prediction term in the style of I-JEPA improve the frozen embeddings for classification and anomaly detection but raise the zero-shot forecasting error (Figure~\ref{fig:tradeoff}). The position encoding mainly affects zero-shot forecasting, with an effect whose sign depends on the tokenizer. Factored attention across channels and the alternative synthetic generators change the scores only marginally.
\end{itemize}

%% file: sections/02_related_work.tex
\section{Related Work}
\label{sec:related}
\paragraph{Forecasting models.} Most deep learning work on time series has focused on forecasting. Supervised models are trained on one dataset at a time. Among the classic ones, PatchTST splits each channel into patches and models it independently, iTransformer \citep{liu2024itransformer} embeds each channel as a single token and attends across channels, and DLinear \citep{zeng2023dlinear} shows that a linear model applied to each channel is already a strong baseline. Their ranking, however, depends on the evaluation setup, and \citet{brigato2026nochampions} find that no single model is best across benchmarks. Foundation models instead pretrain one network on a large corpus and forecast unseen series zero-shot. TimesFM pretrains a patched decoder, Chronos trains a language model over quantized values, and Moirai uses a masked encoder that handles any number of variates. Later models broadened these designs. Time-MoE \citep{shi2025timemoe} scales a decoder to billions of parameters with a mixture of experts, Sundial \citep{liu2025sundial} generates forecasts with a flow matching objective, FlowState \citep{graf2026flowstate} pairs a state space encoder with a functional basis decoder to adapt to unseen sampling rates, and TabPFN-TS \citep{hoo2025tabpfnts} casts forecasting as regression with a pretrained tabular model. A newer generation has further improved zero-shot accuracy. Moirai 2.0 \citep{liu2025moirai2} moves to a decoder only design trained with a quantile loss, TimesFM 3.0 \citep{timesfm3} and Chronos-2 add multivariate forecasting, Toto 2.0 scales to 2.5B parameters, and TiRex replaces the Transformer with an xLSTM.

\paragraph{Classification models.} Time series classification is usually evaluated on the univariate UCR \citep{ucrarchive2019} and multivariate UEA \citep{uea} archives. A common approach learns representations without labels and then fits a classifier on top of them. T-Loss \citep{franceschi2019tloss} trains an encoder with a triplet loss over subseries, TNC \citep{tonekaboni2021tnc} learns to distinguish windows within a temporal neighborhood from distant ones, and TS2Vec \citep{yue2022ts2vec} contrasts representations of augmented views at several time scales. MiniRocket \citep{dempster2021minirocket} instead applies a small fixed set of convolutional kernels and pools their outputs, and remains a strong and efficient baseline. More recently, Mantis \citep{mantis} pretrains a Transformer with contrastive learning as a foundation model for classification, and MantisV2 \citep{feofanov2026mantisv2} pretrains on synthetic series and refines the architecture and the aggregation of its embeddings to narrow the gap between frozen and fine tuned encoders.

\paragraph{Anomaly detection models.} Time series anomaly detection methods typically score each timestep by how poorly it is reconstructed or predicted, or by how far its subsequence lies from the rest of the series. OmniAnomaly \citep{su2019omnianomaly} and USAD \citep{audibert2020usad} learn to reconstruct normal multivariate behavior, with a stochastic recurrent model and adversarially trained autoencoders respectively, and flag points they reconstruct poorly. Anomaly Transformer \citep{xu2022anomalytransformer} instead scores each point by the discrepancy between its attention over the series and a prior concentrated on its neighbors. Classical detectors built on k-Shape clustering \citep{paparrizos2015kshape} and on subsequence graphs \citep{boniol2020series2graph} remain competitive on univariate series. The TSB-AD benchmark \citep{tsbad} evaluates 40 detectors on 1070 series from 40 datasets and finds that simple architectures and statistical methods often perform better than neural ones. More recently, pretrained detectors aim to find anomalies in unseen series zero-shot. DADA \citep{shentu2025dada} pretrains a masked reconstruction model on data from many domains, and TimeRCD \citep{lan2026timercd} pretrains on synthetic series with labeled anomalies and scores a pattern by comparing it with its surrounding context.

\paragraph{Foundation models.} Only a few models are pretrained to serve several task families rather than forecasting alone. MOMENT pretrains a Transformer encoder with masked reconstruction and is evaluated on forecasting, classification, anomaly detection, and imputation, and UniTS \citep{gao2024units} covers the same tasks with a single model that represents each task with its own tokens. CHARM \citep{dutta2026giving} learns multivariate representations with a joint embedding predictive architecture (JEPA) \citep{lecun2022path,assran2023ijepa}, predicting in latent space rather than reconstructing raw values, and evaluates its frozen embeddings on classification, forecasting, and anomaly detection. More recent models extend masked pretraining to further tasks. TSPulse \citep{ekambaram2026tspulse} learns temporal, spectral, and semantic embeddings with about 1M parameters for classification, anomaly detection, imputation, and similarity search, GTM \citep{he2026gtm} combines reconstruction and autoregressive objectives through hybrid masking, and Zeus \citep{fu2026zeus} trains with several masking objectives to perform forecasting, imputation, anomaly detection, and classification without tuning for each task.

%% file: sections/03_architecture.tex
\section{Architecture}
\label{sec:arch}
\begin{figure}[t]
  \centering
  \includegraphics[width=\textwidth]{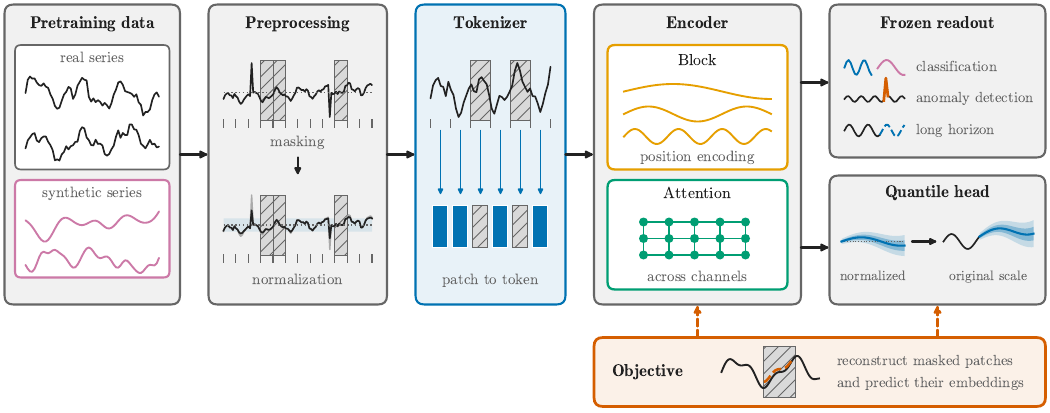}
  \caption{The pipeline of the base model. The colored panels mark the five design decisions of Section~\ref{sec:ablations}.}
  \label{fig:pipeline}
\end{figure}

A time series foundation model is determined by its pretraining data, its training recipe, and its architecture. We fix the optimizer and schedule of the recipe throughout and vary the architecture, the objective, and the synthetic part of the pretraining data. The pipeline has four stages (Figure~\ref{fig:pipeline}). A series is normalized to a common scale, a tokenizer maps it to a sequence of tokens, an encoder mixes information across the tokens, and a head decodes the resulting embeddings into predictions, which are returned to the original scale. The encoder can be any sequence model, for example a Transformer in MOMENT or an xLSTM in TiRex.

The rest of this section makes the pipeline concrete. Section~\ref{sec:arch-problem} states the problem these models solve and Section~\ref{sec:arch-baseline} defines the base model and its training. Section~\ref{sec:ablations} then describes the alternatives substituted at each stage. The evaluation protocol is given in Section~\ref{sec:experiments}, and exact settings in Appendices~\ref{app:hparams}, \ref{app:base}, and~\ref{app:pretrain}.

\subsection{Problem Formulation}
\label{sec:arch-problem}
Let $\mathbf{X}\in\mathbb{R}^{C\times T}$ be a window of $T$ timesteps, indexed by $t$, of a time series with $C$ channels, indexed by $c$, and let $\mathcal{D}$ be the pretraining corpus, a large unlabeled collection of such series from real and synthetic sources that spans many domains and sampling frequencies, with $C$ varying across series. A time series foundation model is pretrained once on $\mathcal{D}$ and then applied to unseen series without further training of its weights. Its learned components are the tokenizer $e_\phi$, the encoder $f_\theta$, whose output $\mathbf{Z}$ has one embedding per token, and the prediction head $g_\psi$. We evaluate such a model in two regimes, with one set of pretrained weights serving both. The first is zero-shot forecasting, and the second reads frozen embeddings to perform classification, anomaly detection, and long horizon forecasting.

\paragraph{Zero-shot forecasting.} Given a context $\mathbf{X}_{:,1:T_{\mathrm{ctx}}}$ of length $T_{\mathrm{ctx}}$, the model predicts the next $H$ timesteps, the horizon, of every channel without any training on the target series. The context is followed by $H$ masked positions, so the model processes a window of length $T=T_{\mathrm{ctx}}+H$ and outputs quantiles $\hat{\mathbf{Q}}\in\mathbb{R}^{C\times T\times K}$ at levels $\mathcal{Q}=\{\tau_1,\dots,\tau_K\}$. Rather than a single trajectory, the entries at the masked positions, $\hat{\mathbf{Q}}_{:,T_{\mathrm{ctx}}+1:T}\in\mathbb{R}^{C\times H\times K}$, summarize the conditional distribution $p(\mathbf{X}_{:,T_{\mathrm{ctx}}+1:T}\mid\mathbf{X}_{:,1:T_{\mathrm{ctx}}})$. We consider both short and long horizons $H$.

\paragraph{Frozen embeddings for downstream tasks.} The encoder is frozen, and its embeddings are the input to a lightweight readout $r$, the only component fit on downstream data. How the embeddings are aggregated depends on the task. For classification, the embeddings $\mathbf{Z}$ of each channel are averaged over tokens, the channel averages are concatenated into a single vector, and $r$ predicts a label $y\in\mathcal{Y}$ for the whole series. For anomaly detection, $r$ assigns each timestep a score $s_t\in\mathbb{R}$ from the embeddings that cover it, with higher scores indicating anomalous behavior. For long horizon forecasting, $r$ maps the embeddings of all context patches of each channel to the next $H$ values of that channel.

\subsection{Base Model}
\label{sec:arch-baseline}
The base model is the patch Transformer of \citeauthor{wen2026revisiting}. It is competitive on GIFT-Eval zero-shot forecasting with far more elaborate systems despite its plain architecture, so it is a strong starting point, and no specialized component can distort the effect of the decision we vary.

The base model is channel independent. Each of the $C$ channels is processed as a separate univariate series $\mathbf{x}=\mathbf{X}_{c,:}\in\mathbb{R}^{T}$ by the stages below, the outputs are stacked across channels, and all target positions are predicted in a single forward pass.

\paragraph{Patching and masking.} The series is truncated to a fixed window length $T=8192$, or padded when it is shorter (Appendix~\ref{app:base}), and split into $N=T/L$ nonoverlapping patches $\mathbf{p}_1,\dots,\mathbf{p}_N\in\mathbb{R}^{L}$ of length $L=16$, indexed by $i$. A binary mask $\mathbf{m}\in\{0,1\}^{T}$ marks the timesteps to be predicted ($m_t=1$) and the visible ones ($m_t=0$), and $\mathbf{m}_i\in\{0,1\}^{L}$ is its part within patch $i$. It is generated by Contiguous Patch Masking (CPM), introduced with TiRex, which hides whole blocks of $N_{\mathrm{cpm}}$ consecutive patches at random positions aligned with patch boundaries rather than scattered points, so the model must infer dynamics across a gap rather than interpolate between neighbors. A short random run of masked patches at the end of each sample biases training toward forecasting, and the block size shrinks on short series so that some visible context always remains. Padded patches are excluded from attention and from the loss.

\paragraph{Normalization.} For each channel, the mean and standard deviation are computed from the visible, nonpadded timesteps only, so that the targets do not influence the normalization,
\begin{equation}
  \mu=\frac{\sum_t (1-m_t)\,x_t}{\sum_t (1-m_t)},\qquad
  \sigma^2=\frac{\sum_t (1-m_t)\,(x_t-\mu)^2}{\sum_t (1-m_t)}.
  \label{eq:stats}
\end{equation}
This is reversible instance normalization \citep{kim2022revin} restricted to visible timesteps, with $\sigma$ replaced by $1$ when it is close to zero. As in Chronos-2, the standardized values $(x_t-\mu)/\sigma$ then pass through an outlier suppressing transform, which gives the normalized values
\begin{equation}
  \bar{x}_t=\operatorname{asinh}\big((x_t-\mu)/\sigma\big).
  \label{eq:asinh}
\end{equation}
The pair $(\mu,\sigma)$ is stored to invert the normalization at the output (\Eqref{eq:invert}).

\paragraph{Tokenization.} The tokenizer $e_\phi$ maps each patch to a token $\mathbf{h}_i\in\mathbb{R}^{d}$ of dimension $d$. Its input is the normalized patch $\bar{\mathbf{p}}_i\in\mathbb{R}^{L}$, obtained by applying \Eqref{eq:asinh} to $\mathbf{p}_i$, with its masked timesteps set to zero, $\mathbf{u}_i=\bar{\mathbf{p}}_i\odot(\mathbf{1}-\mathbf{m}_i)$, where $\odot$ is the elementwise product and $\mathbf{1}$ the all ones vector. In the base model its first stage is a linear projection $\mathbf{W}\in\mathbb{R}^{d\times L}$, followed by a gated residual block that all tokenizers in this study share,
\begin{equation}
  e_\phi(\mathbf{u}_i)=f_{\mathrm{res}}(\mathbf{v}_i)+f_{\mathrm{out}}\big(\operatorname{sigmoid}(f_{\mathrm{in}}(\mathbf{v}_i))\big),\qquad
  \mathbf{v}_i=\mathbf{W}\mathbf{u}_i\in\mathbb{R}^{d},
  \label{eq:tokenizer}
\end{equation}
with $f_{\mathrm{res}}$, $f_{\mathrm{in}}$, and $f_{\mathrm{out}}$ linear. The token of every masked patch is then replaced by a learned mask embedding $\mathbf{h}_{\mathrm{mask}}\in\mathbb{R}^{d}$, so the encoder receives no information about the values it must predict. \citeauthor{wen2026revisiting} instead concatenate the patch with its mask before the gated residual block. We use the mask embedding throughout this study.

\paragraph{Encoder.} The encoder $f_\theta$ adds learned absolute position embeddings to the tokens $\mathbf{E}=(\mathbf{h}_1,\dots,\mathbf{h}_N)$ and applies a stack of $N_{\mathrm{layer}}=20$ Transformer blocks of width $d=384$, giving $\mathbf{Z}=f_\theta(\mathbf{E})\in\mathbb{R}^{N\times d}$ with rows $\mathbf{z}_1,\dots,\mathbf{z}_N$. Each block applies LayerNorm \citep{ba2016layernorm} before each sublayer, full self attention with bias terms over the $N$ tokens of a channel, and a GELU feed forward layer \citep{hendrycks2016gelu}. \citeauthor{wen2026revisiting} use $d=1024$ in their headline model, and we use the smallest width of their scaling study, $d=384$, so that pretraining one encoder per variant stays affordable.

\paragraph{Quantile head and objective.} The head $g_\psi$ is a gated residual block like the tokenizer. It decodes each embedding $\mathbf{z}_i$ into $K=99$ quantiles, at levels $\mathcal{Q}=\{0.01,0.02,\dots,0.99\}$, for every one of the $L$ timesteps of its patch. Stacking the patches of all channels gives the quantiles $\hat{\mathbf{Q}}\in\mathbb{R}^{C\times T\times K}$ of Section~\ref{sec:arch-problem}. Quantiles never cross, because the head predicts nonnegative increments between adjacent levels. The map from series to quantiles is deterministic, so predictive uncertainty is represented by the quantiles rather than by sampling. The quantiles are returned to the original scale by
\begin{equation}
  \hat{\mathbf{X}}=\sinh(\hat{\mathbf{Q}})\,\sigma+\mu,
  \label{eq:invert}
\end{equation}
which inverts \Eqref{eq:asinh} and the standardization. Training minimizes the pinball loss on masked timesteps,
\begin{equation}
  \mathcal{L}_{\mathrm{rec}}=\frac{1}{\sum_t m_t}\sum_{t} m_t\sum_{\tau\in\mathcal{Q}}\rho_\tau\big(\bar{x}_t-\hat q_t^{(\tau)}\big),\qquad
  \rho_\tau(\delta)=\max\big(\tau\delta,(\tau-1)\delta\big),
  \label{eq:loss}
\end{equation}
where $\hat q_t^{(\tau)}$ is the prediction of level $\tau$ at timestep $t$ of a channel, and the loss is averaged over channels. When the masked timesteps are the final $H$, \Eqref{eq:loss} is exactly the forecasting loss, so the pretrained model forecasts zero-shot without further training. Because masked blocks can occur anywhere in a series, the encoder learns to represent every part of it, which allows its embeddings to serve the downstream tasks of Section~\ref{sec:arch-problem}.

\paragraph{Pretraining data.} The pretraining corpus $\mathcal{D}$ is a two level mixture. At the first level, a training series $\mathbf{x}$ comes from the real corpus with probability $1-p_{\mathrm{syn}}$ and from a synthetic generator with probability $p_{\mathrm{syn}}=0.5$,
\begin{equation}
  \mathbf{x}\sim(1-p_{\mathrm{syn}})\,\mathcal{D}_{\mathrm{real}}+p_{\mathrm{syn}}\,\mathcal{G},
  \label{eq:mixture}
\end{equation}
where $\mathcal{D}_{\mathrm{real}}$ is the real corpus GIFT-Eval-Pretrain and $\mathcal{G}$ is the synthetic generator. At the second level, $\mathcal{G}$ draws a series either from a Gaussian process prior (KernelSynth) or from a convex combination of real series (TSMixup), and both were introduced with Chronos. KernelSynth and TSMixup are drawn with weights $5$ and $2$, which \citeauthor{wen2026revisiting} chose to reflect the sizes of their two synthetic corpora. Within the real corpus, every dataset receives the same weight regardless of its size, except that datasets with fewer than 100 univariate series receive weight $0.01$, so that many small datasets cannot dominate training. Real series are sampled one channel at a time, consistent with the channel independent model. Every training example is drawn independently from this mixture, so data are sampled with replacement and there are no epochs over the corpus. Within a dataset, a series and a window of length $T$ are drawn uniformly at random. The generator hyperparameters are given in Appendix~\ref{app:pretrain}.

\paragraph{Training.} The base model and every variant are pretrained with the same optimizer, schedule, and number of steps, namely AdamW for 100{,}000 steps at a peak learning rate of $3\times10^{-4}$ with batches of 2{,}048 univariate series (Appendix~\ref{app:hparams}), and Appendix~\ref{app:compute} gives the compute. Apart from the exceptions stated in Section~\ref{sec:ablations}, each variant changes only the decision under study, so differences between variants cannot be attributed to the training procedure.

%% file: sections/04_ablation_design.tex
\section{Design Decisions and Variants}
\label{sec:ablations}
The base model of Section~\ref{sec:arch-baseline} composes a tokenizer, an encoder, and a quantile head,
\begin{equation}
  \mathbf{h}_{c,i}=e_\phi(\mathbf{u}_{c,i}),\qquad
  \mathbf{Z}=f_\theta(\mathbf{E};\,\mathcal{B},\mathcal{A}),\qquad
  \hat{\mathbf{Q}}=g_\psi(\mathbf{Z}),
  \label{eq:pipeline}
\end{equation}
where $\mathbf{h}_{c,i}$ is the token of patch $i$ of channel $c$, computed from its normalized values $\mathbf{u}_{c,i}$ with the masked timesteps set to zero, $\mathbf{E}$ collects the tokens of all channels, $\mathcal{B}$ is the block that the encoder stacks, and $\mathcal{A}$ is the attention support, the set of tokens that each token may attend to. We study five decisions, namely the tokenizer $e_\phi$, the block $\mathcal{B}$, the attention support $\mathcal{A}$, the objective $\mathcal{L}$, and the synthetic generator $\mathcal{G}$ of \Eqref{eq:mixture}. The quantile head $g_\psi$ is fixed.

Each decision is varied in its own family of variants, and later families start from models that carry earlier choices. We state the starting model of each family below, and we report the parameter count of every variant (Appendix~\ref{app:variants}), since some changes alter the size of the model.

\paragraph{Tokenizer $e_\phi$.} Vision Transformers embed a patch with a linear projection \citep{dosovitskiy2021vit}, whereas wav2vec 2.0 learns its features from the raw waveform with a convolutional encoder \citep{baevski2020wav2vec2}. A time series is, like audio, continuous, sampled at widely varying rates, and dominated by local shape, so a linear projection of the patch may not suffice. Every tokenizer ends with the gated residual block of \Eqref{eq:tokenizer} and replaces only the linear projection $\mathbf{W}$ before it. We compare a strided dilated TCN \citep{bai2018tcn}, whose first layer has stride $L$ and whose later layers convolve over neighboring patches as in CHARM, a pooled TCN that applies the same kind of network at stride one over the timesteps, a strided convolutional stack in the style of wav2vec 2.0 (wav2vec style), a single convolution in the style of Informer \citep{informer2021} (Informer style), and a linear map of the Fourier coefficients of each patch in the style of FITS \citep{xu2024fits} (FITS style). The pooled TCN and the Informer style convolution average their outputs over the $L$ timesteps of each patch, so every tokenizer yields $N$ tokens per channel and the cost of the encoder does not depend on the tokenizer. All of them are compared in the base model.

\paragraph{Block $\mathcal{B}$.} The base model uses the standard Transformer block, which we call the standard block, with LayerNorm, a GELU feed forward layer, and learned absolute position embeddings. Language and vision models have since converged on a different block, which we call the modern block. It replaces the components of the standard block with RMSNorm \citep{zhang2019rmsnorm}, a SwiGLU feed forward layer \citep{shazeer2020glu}, rotary position embeddings \citep{su2021roformer}, and query and key normalization \citep{henry2020qknorm}, and drops the attention biases. These components were tuned on text and images, whereas time series tokens are continuous patches at heterogeneous sampling rates whose position is metric rather than merely ordinal, since a lag of ten steps has a physical meaning. It is therefore an open question whether the modern block transfers. Its components are almost always adopted together, so we compare the two blocks as a whole, once with the linear projection and once with the strided TCN. The one component we vary on its own is the position encoding, where the mismatch with text is sharpest. We replace the learned absolute embeddings with rotary embeddings, with a learned encoding of time features in the style of Time2Vec \citep{kazemi2019time2vec}, or with both, in pairs of models that differ only in the position encoding. Because the position encoding acts on the tokens and interacts with the block, we test rotary embeddings with the linear projection, the pooled TCN, and the wav2vec style tokenizer in the standard block, all three encodings with the strided TCN in the standard block, and rotary embeddings and Time2Vec with the strided TCN in the modern block (Appendix~\ref{app:variants}). Apart from these changes, the variants start from the base model.

\paragraph{Attention support $\mathcal{A}$.} The channels of a multivariate series interact, and the question is whether the encoder should model these interactions or treat each channel on its own. A Vision Transformer fuses the color channels of a patch into one token, so its channels are fully mixed before attention, which then operates over space alone. Time series channels, in contrast, differ in number and meaning across datasets and have no canonical order, and channel independent models such as PatchTST are often more robust than models that mix channels \citep{han2023capacity}. For a series with $C$ channels, the tokens $\mathbf{E}$ of \Eqref{eq:pipeline} form a grid $\{\mathbf{h}_{c,i}\}$ over channels $c\in\{1,\dots,C\}$ and patches $i\in\{1,\dots,N\}$, and we write $[C]$ and $[N]$ for these index sets. The variants differ in the set $\mathcal{A}(c,i)$ of tokens that token $(c,i)$ attends to, with $k$ indexing the layers of the encoder,
\begin{align}
  \text{channel independent (base)}\quad & \mathcal{A}(c,i)=\{(c,j)\mid j\in[N]\},\label{eq:attn-base}\\
  \text{joint}\quad & \mathcal{A}(c,i)=\{(c',j)\mid c'\in[C],\ j\in[N]\},\label{eq:attn-joint}\\
  \text{factored}\quad & \{(c,j)\mid j\in[N]\}\ \text{then}\ \{(c',i)\mid c'\in[C]\}\ \text{in every block},\label{eq:attn-factored}\\
  \text{factored in separate layers (21 layers)}\quad & \{(c,j)\mid j\in[N]\}\ \text{in layers}\ k\not\equiv 0,\ \ \{(c',i)\mid c'\in[C]\}\ \text{in layers}\ k\equiv 0 \pmod 3.\label{eq:attn-separate}
\end{align}
Joint attention (\Eqref{eq:attn-joint}) covers all $CN$ tokens of a series in one attention layer. In the factored encoder (\Eqref{eq:attn-factored}), every block applies attention over time within each channel and then attention over channels at each patch, before its feed forward layer. The last variant (\Eqref{eq:attn-separate}) places the two supports in separate layers, each with its own feed forward layer, as in Toto, which uses 11 time layers for every channel layer. We use a denser pattern of two time layers followed by one channel layer, with 21 layers so that the pattern divides the depth. Mixing channels requires multivariate training data, so these variants sample real series with all of their channels and pack the channels of several series into one batch row, whereas the channel independent model samples one channel at a time. These variants start from the model with the modern block and the strided TCN. We therefore compare architecture and data layout together, and ask whether mixing channels helps at this scale and whether its effect differs between univariate and multivariate tasks.

\paragraph{Objective $\mathcal{L}$.} Almost every time series foundation model predicts values of the series, by forecasting, as in TimesFM, Chronos, Moirai, TiRex, Toto, and Chronos-2, or by masked reconstruction, as in MOMENT and the base model. A target in value space requires the encoder to represent every detail of the signal, including noise that the context cannot predict. Such detail matters for forecasting but not necessarily for classification or anomaly detection. In vision, predicting the representations of masked regions instead of their pixels, as in the image variant of JEPA (I-JEPA), discards this detail and yields features that transfer well to a linear probe. For time series, latent prediction has mostly appeared inside complete systems that change several things at once, such as TS-JEPA \citep{ennadir2024tsjepa}, CHARM, LaT-PFN \citep{verdenius2024latpfn}, and Pythia \citep{dai2026pythia}, and EIDOS \citep{zhou2026eidos} finds that it helps only when grounded in the raw signal. We therefore test it as a single decision.

The base model reconstructs the masked values by minimizing $\mathcal{L}_{\mathrm{rec}}$ (\Eqref{eq:loss}). Starting from the model with factored attention, every other variant keeps this term and the quantile head, and adds an auxiliary term that is computed in representation space,
\begin{equation}
  \mathcal{L}=\mathcal{L}_{\mathrm{rec}}+\lambda\,\mathcal{L}_{\mathrm{aux}},
  \label{eq:latent}
\end{equation}
so all variants forecast with the same kind of head and differ in what else the encoder is asked to predict. Write $\mathbf{Z}=f_\theta(\mathbf{E})$ for the embeddings of the masked input, with rows $\mathbf{z}_i$ as in Section~\ref{sec:arch-baseline} and the channel index dropped, $\mathcal{M}$ for the set of patches that contain a masked timestep, $\operatorname{sg}$ for the stop gradient operator, and $\ell_{\mathrm{s}}$ for the smooth $\ell_1$ loss. I-JEPA uses a predictor $P_\omega$ that maps the context embeddings to the embeddings $\tilde{\mathbf{Z}}=f_{\tilde\theta}(\mathbf{E}^{\mathrm{full}})$ of a target encoder, whose weights $\tilde\theta$ are an exponential moving average of $\theta$ \citep{grill2020byol} and which sees the tokens $\mathbf{E}^{\mathrm{full}}$ of the unmasked series, and next latent prediction \citep{teoh2025nextlat} uses a dynamics network $D_\xi$ that predicts the embedding of the next patch,
\begin{align}
  \text{I-JEPA}\quad & \mathcal{L}_{\mathrm{aux}}=\frac{1}{|\mathcal{M}|}\sum_{i\in\mathcal{M}}\ell_{\mathrm{s}}\big(P_\omega(\mathbf{Z})_i,\ \operatorname{sg}[\mathrm{LN}(\tilde{\mathbf{z}}_i)]\big),\\
  \text{next latent}\quad & \mathcal{L}_{\mathrm{aux}}=\frac{1}{N-1}\sum_{i=1}^{N-1}\ell_{\mathrm{s}}\big(D_\xi(\mathbf{z}_i,\mathbf{h}_{i+1}),\ \operatorname{sg}[\mathbf{z}_{i+1}]\big),
\end{align}
where $\tilde{\mathbf{z}}_i$ is row $i$ of $\tilde{\mathbf{Z}}$ and $\mathrm{LN}$ is layer normalization without learned parameters. The other two variants are data2vec \citep{baevski2022data2vec}, whose target is the average of the top 12 layers of a moving average teacher, and SIGReg, sketched isotropic Gaussian regularization \citep{balestriero2025lejepa}, in which a single shared encoder produces both the context and the target embeddings, as in LeWorldModel \citep{maes2026lewm}, and a regularizer toward an isotropic Gaussian replaces the moving average target as the defense against representation collapse. The quantile head of the I-JEPA setup decodes the output of the predictor, and we connect it either through the predictor, by backpropagating $\mathcal{L}_{\mathrm{rec}}$ into the encoder, or as a detached head, trained on the predictor output after a stop gradient so that the encoder learns from the latent term only. Latent objectives are little explored for time series, so we sweep $\lambda$ for I-JEPA and next latent rather than fix it (Appendix~\ref{app:variants}).

Because the objective determines which networks exist and are trained, the loss and the architecture cannot be separated, and we compare complete training setups. The I-JEPA and SIGReg setups use an encoder with $N_{\mathrm{layer}}=8$ and a predictor with 12 layers of width 384, rather than the encoder with $N_{\mathrm{layer}}=20$ of the other setups. Zero-shot forecasts pass through both networks and so keep the depth of the other setups, and the setups are trained without gradient clipping (Appendix~\ref{app:pretrain}). Unlike in vision, our predictor is deeper than the encoder, and this split was not tuned. The parameter counts of the setups differ, for example through the target encoder, and are reported in Table~\ref{tab:params} of Appendix~\ref{app:variants}.

\paragraph{Synthetic generator $\mathcal{G}$.} Synthetic series supply much of the pretraining data of time series foundation models, yet few studies vary the generators, and the common ones, KernelSynth and TSMixup, produce univariate series. We ask whether generators that impose structure across channels help, which also makes the synthetic data usable by an encoder that mixes channels. In the mixture of \Eqref{eq:mixture}, the base model uses $p_{\mathrm{syn}}=0.5$ and a generator $\mathcal{G}$ that draws from KernelSynth and TSMixup with weights $5$ and $2$ (Section~\ref{sec:arch-baseline}), and we vary only $\mathcal{G}$, starting from the model with the modern block, the strided TCN, and factored attention. Most of the generators we compare follow the causal graph prior of ApolloPFN \citep{potapczynski2026apollopfn}, which propagates root signals through a random directed acyclic graph. We add it to KernelSynth and TSMixup as a third component with weight $3$, in three forms, with roots drawn from KernelSynth and TSMixup and a fixed noise level (fixed noise), with the same roots and noise proportional to the signal (proportional noise), and with sinusoidal roots. We also use it as the only synthetic generator, with roots drawn from KernelSynth and TSMixup, and as a multigraph prior with at most 16 channels and up to four graphs per sample, which we vary in three ways, by making the channels independent, by drawing the number of channels from a heavy tailed distribution, and by drawing the roots from KernelSynth only (Appendix~\ref{app:variants}). We further add a prior that follows TimePFN \citep{taga2025timepfn}, which forms each channel as a random convex combination of latent KernelSynth and TSMixup series, a linear model of coregionalization. These generators produce multivariate samples, so every model in this family, including the one that keeps KernelSynth and TSMixup, is trained with factored attention on batches of multivariate series.

%% file: sections/05_experiments.tex
\section{Experiments}
\label{sec:experiments}
Every model of Section~\ref{sec:ablations} is pretrained once and evaluated in the two regimes of Section~\ref{sec:arch-problem}, zero-shot forecasting with the quantile head $g_\psi$ and frozen embeddings read by a readout $r$. Section~\ref{sec:setup} describes the benchmarks, readouts, and metrics, and Section~\ref{sec:results} compares the variants of each decision. Appendix~\ref{app:baselines} places the base model and the best variant next to published results on each benchmark (Figure~\ref{fig:best}), and Appendix~\ref{app:qualitative} shows what the base model produces on each of them.

\subsection{Evaluation Protocol}
\label{sec:setup}
The pretrained weights are not updated on any downstream task. Where a readout is needed, $r$ is the only component fit on downstream data, and it is the same for every model, so differences between models reflect their embeddings $\mathbf{Z}$ rather than the readout. Exact settings are given in Appendix~\ref{app:metrics} and dataset lists in Appendix~\ref{app:datasets}.

\paragraph{Classification.} We use the 128 univariate datasets of the UCR archive and the 27 multivariate datasets of the UEA archive used by MantisV2, with their standard train and test splits. Each series is standardized per channel and passed through the $\operatorname{asinh}$ transform of \Eqref{eq:asinh}, embedded at its own length, and its embeddings $\mathbf{Z}$ are averaged over tokens. For a univariate series this gives one vector in $\mathbb{R}^{d}$. For a multivariate series we concatenate the averages of the $C$ channels into a vector in $\mathbb{R}^{Cd}$, following the setup of MantisV2. Since each channel is standardized before it is embedded, these features carry neither the level nor the scale of the series, and Appendix~\ref{app:stats} reports the effect of appending them. The readout $r$ is a logistic regression on standardized features with a fixed regularization strength, fit on the training split, and we report test accuracy averaged over the datasets of each archive.

\paragraph{Anomaly detection.} We use the evaluation split of TSB-AD, with 350 univariate series (TSB-AD-U) and 180 multivariate series (TSB-AD-M), and a scorer that is not trained. Each series is cut into windows of 128 timesteps with stride 16, and a window is embedded by averaging $\mathbf{Z}$ over tokens and, for multivariate series, over channels. The score of a window is its mean cosine distance to its $k=3$ nearest windows from the training portion of the series, the part before the train and test boundary that TSB-AD specifies, and the score $s_t$ of timestep $t$ is the mean score of the windows that cover it. These settings were chosen for the base model and carried forward to every model, since tuning them per model would be too expensive. We report VUS-PR \citep{paparrizos2022vus}, averaged over the series of each split, and keep the two splits apart.

\paragraph{Long horizon forecasting.} We use ETTh1, ETTh2, ETTm1, and ETTm2 of \citeauthor{informer2021}, and Weather \citep{autoformer2021} with their standard chronological splits, a lookback of 512 timesteps, and horizons $H\in\{96,192,336,720\}$. For each horizon, $r$ is a linear map from the concatenated embeddings of all patches of the lookback window of a channel to its next $H$ values, in the instance normalized scale of the lookback window, as in MOMENT\textsubscript{LP} \citep{moment}. The map is either shared by all channels or fit separately for each channel, and this choice and the learning rate, weight decay, and input dropout are all made on the validation split. It is trained on the training split with early stopping on the validation split. We report MSE on data standardized with training statistics, averaged over the four horizons of each dataset and then over the five datasets.

\paragraph{Zero-shot forecasting.} We use the 97 configurations of GIFT-Eval, which span 7 domains and short, medium, and long horizons, with a context and horizon of at most 8192 timesteps together. Forecasts are the quantiles $\hat{\mathbf{Q}}$ of the quantile head (Section~\ref{sec:arch-problem}). Following the benchmark, we score the levels $0.1,0.2,\dots,0.9$ by the mean weighted quantile loss, an approximation of CRPS \citep{gneiting2007crps}, divide the CRPS of each configuration by that of seasonal naive, and take the geometric mean over configurations, so a value below 1 improves on seasonal naive. MASE is aggregated in the same way and reported in Appendix~\ref{app:baselines}.

\definecolor{betterc}{HTML}{1B86BA}\definecolor{worsec}{HTML}{D1452F}
\newcommand{\better}[1]{\textcolor{betterc}{\textbf{#1}}}
\newcommand{\worse}[1]{\textcolor{worsec}{\textbf{#1}}}

\subsection{Results}
\label{sec:results}
\suppressfloats[t]
We build the model one decision at a time. For each decision we compare its variants with the model they modify, and we carry one choice forward, with the reason given in the text (Figures~\ref{fig:tok}--\ref{fig:gen}, with the values in Tables~\ref{tab:tok}--\ref{tab:gen} of Appendix~\ref{app:fulltables}). Each figure names the model its variants start from, and for the block and the position encoding it is named in the label of each group. Panels report accuracy on UCR and UEA, VUS-PR on TSB-AD-U and TSB-AD-M, MSE of long horizon forecasting, and CRPS of zero-shot forecasting (Section~\ref{sec:setup}), each on the same scale for every decision. Each bar is the percent change from the model the variant modifies, signed so that right is better. Because the decisions are studied progressively, each observation holds for the model in which it was made.

Most configurations are trained with a single seed. For each comparison and metric we form a threshold from a paired bootstrap over the units of each benchmark (Appendix~\ref{app:metrics}), which accounts for the finite size of the benchmarks, and we read nothing into differences below it. Gray bands mark the threshold, and bars beyond it are colored, \better{blue} when better and \worse{red} when worse.

In brief, what makes the frozen embeddings better rarely makes zero-shot forecasts better, and often makes them worse. This tension runs through the tokenizer and the objective, the position encoding mostly affects forecasting, joint attention hurts it, and factored attention and the generator change little.

\begin{figure}[!htb]
\centering
\includegraphics[width=\textwidth]{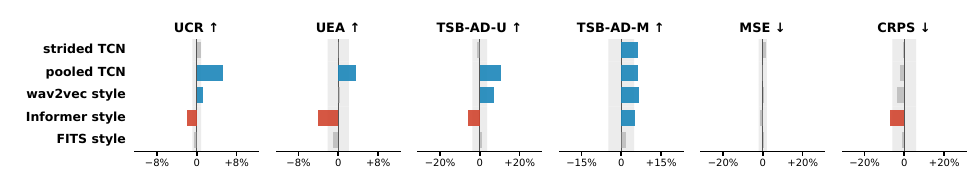}
\caption{\textbf{Tokenizer $e_\phi$}, against the linear projection of the base model. Each bar is the percent change of a variant from the model it modifies, signed so that right is better. Gray bands mark the threshold of each comparison (Appendix~\ref{app:metrics}). Values in Table~\ref{tab:tok}.}
\label{fig:tok}
\end{figure}

\paragraph{Tokenizer $e_\phi$.} We start with what the encoder sees (Figure~\ref{fig:tok}). The tokenizer matters much more for the embeddings than for forecasting. Pooling the TCN gives the best embeddings of any tokenizer, lifting UEA accuracy from $0.696$ to $0.721$, UCR accuracy from $0.782$ to $0.824$, and VUS-PR on TSB-AD-U from $0.487$ to $0.539$, but CRPS rises from $0.531$ to $0.542$. The wav2vec style tokenizer also improves TSB-AD-U, at a similar cost in CRPS ($0.551$). The strided TCN and the FITS style tokenizer stay close to the linear projection. The Informer style tokenizer falls behind on UEA, UCR, and TSB-AD-U, by $0.028$, $0.016$, and $0.028$, and has the highest CRPS ($0.568$). Long horizon MSE barely reacts to any tokenizer, and VUS-PR on TSB-AD-M rises by $0.023$ to $0.025$ for the strided TCN, the pooled TCN, and the wav2vec style tokenizer. The cost in CRPS is not permanent, since with rotary embeddings the wav2vec style tokenizer reaches $0.525$ and keeps its gain on TSB-AD-U.

\begin{figure}[!htb]
\centering
\includegraphics[width=\textwidth]{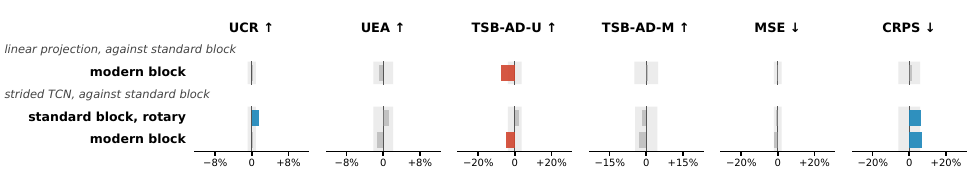}
\caption{\textbf{Block $\mathcal{B}$}, against the standard block, for two tokenizers. Bars are as in Figure~\ref{fig:tok}. Values in Table~\ref{tab:block}.}
\label{fig:block}
\end{figure}
\begin{figure}[!htb]
\centering
\includegraphics[width=\textwidth]{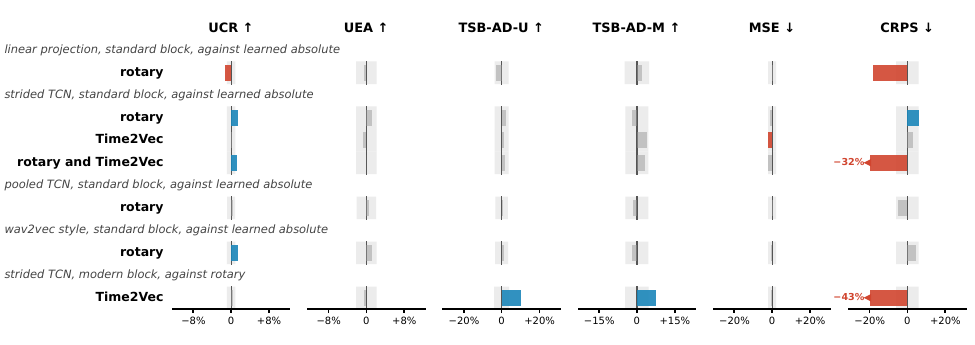}
\caption{\textbf{Position encoding}, in groups of models that differ only in the position encoding, each against the first model of its group, and bars are as in Figure~\ref{fig:tok}. Values in Table~\ref{tab:pe}.}
\label{fig:pe}
\end{figure}

\paragraph{Block $\mathcal{B}$ and position encoding.} The modern block helps forecasting only with the strided TCN, and there mostly through its position encoding (Figures~\ref{fig:block} and~\ref{fig:pe}). With the linear projection it leaves CRPS near that of the base model ($0.522$), and VUS-PR on TSB-AD-U falls by $0.036$. With the strided TCN it lowers CRPS from $0.534$ to $0.497$, yet rotary embeddings in the standard block already reach $0.500$. Rotary embeddings are not a safe default, though, because their effect depends on the tokenizer. They lower CRPS with the strided TCN and with the wav2vec style tokenizer, and raise it with the pooled TCN and the linear projection, by $18\%$ in the latter case. The modern block, which also uses rotary embeddings, shows no such increase with the linear projection, so its other components offset it there, an effect we did not isolate. Time2Vec helps slightly on its own, but CRPS rises above $0.70$ when it is combined with rotary embeddings or substituted for them. The frozen embeddings barely react to any of this, except that Time2Vec in the modern block raises both VUS-PR scores, so the position encoding is mainly a decision about forecasting. We carry the modern block with the strided TCN forward, since it has the lowest CRPS so far and classification close to that of the base model, although VUS-PR on TSB-AD-U falls by $0.029$. The pooled TCN gives better embeddings, but its CRPS never falls below that of the base model, and it adds about 6M parameters (44M against 38M).

\begin{figure}[!htb]
\centering
\includegraphics[width=\textwidth]{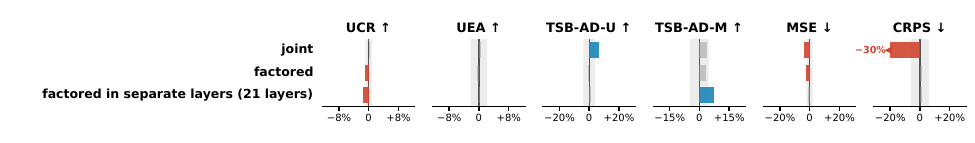}
\caption{\textbf{Attention support $\mathcal{A}$}, against channel independent attention, in the modern block with the strided TCN, and bars are as in Figure~\ref{fig:tok}. Factored in separate layers (21 layers) places the two attention supports in different layers. Values in Table~\ref{tab:attn}.}
\label{fig:attn}
\end{figure}

\paragraph{Attention support $\mathcal{A}$.} Letting the encoder attend across channels changes little, except that joint attention hurts forecasting (Figure~\ref{fig:attn}). UCR and TSB-AD-U are univariate, so any change there reflects training on multivariate batches, not mixing channels at test time. Both forms of factored attention stay close to channel independence on the univariate tasks and in forecasting, with the largest gaps $0.013$ in UCR accuracy for factored in separate layers and $2.6\%$ in MSE for factored. Joint attention raises VUS-PR on TSB-AD-U, but it is the one variant that clearly hurts forecasting, with CRPS rising from $0.497$ to $0.644$. On the multivariate tasks, TSB-AD-M rises modestly with all three variants, from $0.384$ to between $0.397$ and $0.413$, while UEA accuracy stays within $0.003$ of channel independence. Mixing channels in the encoder therefore does not improve on concatenating the channel embeddings in the readout, and in its factored forms it costs little. We continue with factored attention, which keeps the 20 layers of the other models and lets the encoder take the multivariate samples of the generators.

\begin{figure}[!htb]
\centering
\includegraphics[width=\textwidth]{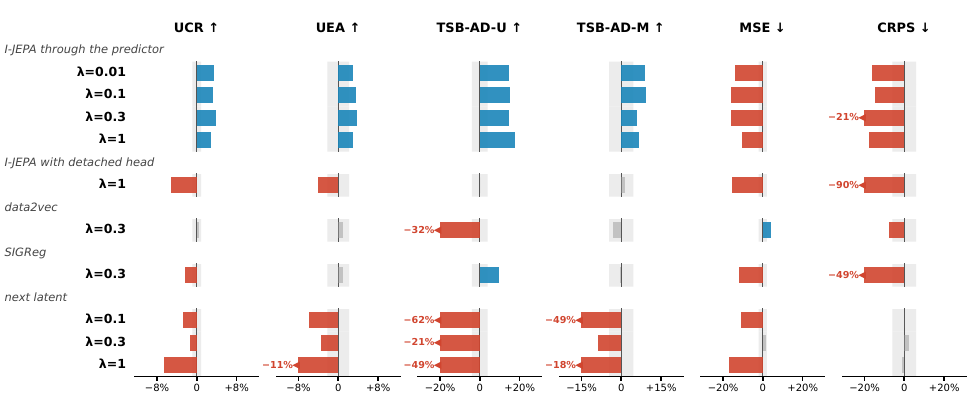}
\caption{\textbf{Objective} $\mathcal{L}=\mathcal{L}_{\mathrm{rec}}+\lambda\mathcal{L}_{\mathrm{aux}}$, against reconstruction (base), starting from factored attention, and bars are as in Figure~\ref{fig:tok}. The I-JEPA and SIGReg setups use an encoder of 8 layers and a predictor of 12 (Section~\ref{sec:ablations}). Values in Table~\ref{tab:obj}.}
\label{fig:obj}
\end{figure}

\paragraph{Objective $\mathcal{L}$.} The objective gives the clearest tradeoff of the study (Figure~\ref{fig:obj}). Adding I-JEPA through the predictor improves the embeddings. UEA accuracy rises from $0.683$ to between $0.703$ and $0.709$, UCR accuracy from $0.784$ to about $0.81$, and VUS-PR on TSB-AD-U from $0.456$ to above $0.52$. Forecasting pays for it, with CRPS up by $15\%$ to $21\%$ and MSE by $10\%$ to $16\%$, and the weight $\lambda$ hardly matters between $0.01$ and $1$. One caveat applies. The I-JEPA setup reads embeddings from an 8 layer encoder and forecasts through a 12 layer predictor (Section~\ref{sec:ablations}), so these runs cannot separate the effect of the latent term from that of the network. The reconstruction gradient is essential, though. With I-JEPA with detached head, where the head is trained on the detached predictor output, accuracy falls on both archives and CRPS nearly doubles. No other latent term reproduces the gains of I-JEPA. data2vec lowers VUS-PR on TSB-AD-U, SIGReg trades UCR accuracy and CRPS for a higher VUS-PR on TSB-AD-U, and next latent gives the lowest CRPS of the study, $0.480$ at $\lambda=0.3$, while degrading anomaly detection and classification at every weight we tried. data2vec also shows that the two forecasting tasks can disagree, since it lowers long horizon MSE by $4\%$ while it raises CRPS by $8\%$. Since every auxiliary term costs either forecasting or the embeddings, we study the generators with the reconstruction objective.

\begin{figure}[!htb]
\centering
\includegraphics[width=\textwidth]{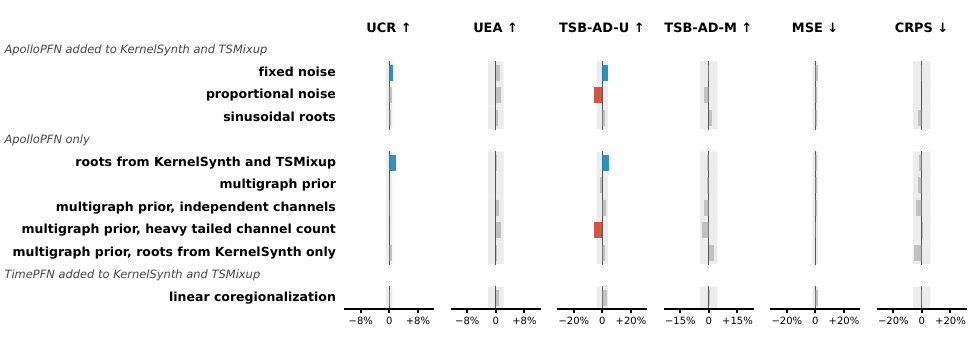}
\caption{\textbf{Synthetic generator $\mathcal{G}$}, against KernelSynth and TSMixup (base), starting from factored attention, with $p_{\mathrm{syn}}=0.5$. Group headings name the prior that is added to KernelSynth and TSMixup or used only, and bars are as in Figure~\ref{fig:tok}. Values in Table~\ref{tab:gen}.}
\label{fig:gen}
\end{figure}

\begin{figure}[t]
  \centering
  \includegraphics[width=\textwidth]{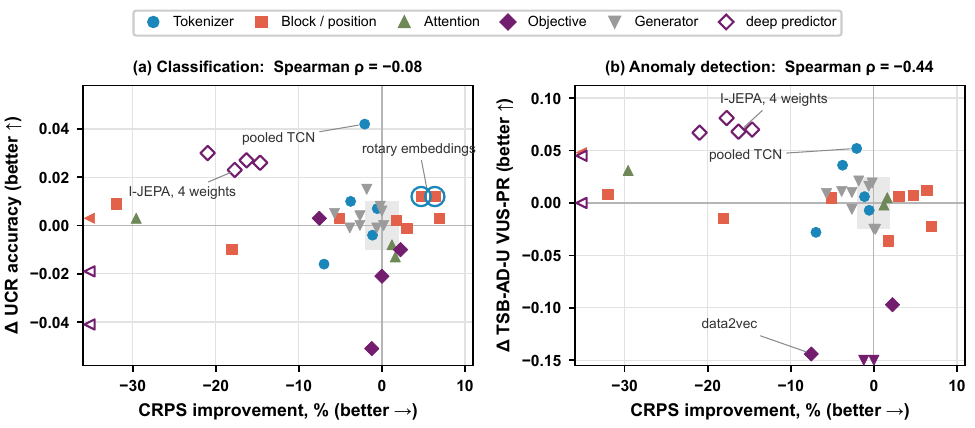}
  \caption{Zero-shot forecasting against the frozen embeddings. Each point is one of the changes of Section~\ref{sec:results}, scored against the model it modifies. Right is a lower zero-shot CRPS on GIFT-Eval in percent, and up is a higher (a) UCR accuracy or (b) VUS-PR on TSB-AD-U in absolute terms. The gray box marks the median threshold, hollow markers are the I-JEPA and SIGReg setups with their 12 layer predictor on an 8 layer encoder, and ringed points improve both axes. Arrows at the edges mark changes beyond the axes.}
  \label{fig:tradeoff}
\end{figure}

\paragraph{Synthetic generator $\mathcal{G}$.} No generator clearly beats KernelSynth and TSMixup (Figure~\ref{fig:gen}). Every variant stays between $0.490$ and $0.519$ in CRPS and within $0.015$ in accuracy on both archives. The largest single gain is ApolloPFN only with roots from KernelSynth and TSMixup on UCR ($0.784$ to $0.799$), and the multigraph prior with roots from KernelSynth only gives the highest CRPS, $0.519$ against $0.491$. Making the channels of the multigraph prior independent barely changes VUS-PR on TSB-AD-M or CRPS, so the dependence between channels that the generators impose does not show up in our benchmarks. Generators with structure across channels should suit an encoder that mixes channels, but at this scale they make only marginal differences, and we see their design as an open problem. Because none of them improved on KernelSynth and TSMixup under reconstruction, there was no gain to carry over, and we did not repeat the comparison with the I-JEPA objective, which already trades forecasting for embeddings and uses a different network. We keep KernelSynth and TSMixup. Figure~\ref{fig:tradeoff} shows all changes together, and Appendix~\ref{app:agreement} reports how the metrics correlate across them.

%% file: sections/06_conclusion.tex
\section{Conclusion}
\label{sec:conclusion}
Recent time series foundation models differ from one another in many design decisions at once and are evaluated mostly on forecasting, which makes it difficult to attribute their performance to individual components and to know whether such attributions carry over to other tasks. To address this, we presented a controlled study of the tokenizer, the Transformer block and its position encoding, the attention support across channels, the pretraining objective, and the synthetic data generator of a patch Transformer for time series. The components were varied progressively under a fixed compute budget, and every model was pretrained once and evaluated with common readouts on classification, anomaly detection, long horizon forecasting, and zero-shot forecasting. The components that determine the quality of the frozen embeddings were found to differ largely from those that determine zero-shot forecasting accuracy. Some convolutional tokenizers and a latent prediction term in the style of I-JEPA improve classification and anomaly detection while increasing the zero-shot error. The position encoding mainly affects zero-shot forecasting and interacts with the tokenizer, and joint attention across channels degrades it. Factored attention across channels and the alternative synthetic generators remain mostly within our thresholds. The benefit of a design decision therefore depends on the task, and evaluating whole systems on forecasting alone would conceal these tradeoffs. Each observation holds for the model in which the decision was studied, at one compute budget and with most configurations trained once.

Since the decisions that improve the embeddings are not those that improve forecasting, a natural next step is to study their effect on retrieval, which our benchmark READ-Bench \citep{pastrana2026readbench} evaluates for historical case retrieval in time series diagnosis.

%% file: appendix/appendix.tex
\section{Appendix}

\localtableofcontents
\vspace{1em}

\makeatletter
\setlength{\@fptop}{0pt}
\setlength{\@fpsep}{10pt}
\setlength{\@fpbot}{0pt plus 1fil}
\makeatother

\input{appendix/a0_hparams.tex}
\input{appendix/a1_base.tex}
\input{appendix/a2_pretrain.tex}
\input{appendix/a3_variants.tex}
\input{appendix/a4_eval.tex}

\input{appendix/a5_results.tex}
\input{appendix/a7_qualitative.tex}
\input{appendix/a6_compute.tex}

%% file: appendix/a0_hparams.tex
\subsection{Hyperparameters}
\label{app:hparams}
Table~\ref{tab:hparams} lists the settings of the base model, its pretraining, and the readouts, which are shared by all models unless a family of variants changes them. The base model and pretraining values follow \citet{wen2026revisiting} except for the width $d$, the learned mask embedding that replaces the concatenation of the mask (Section~\ref{sec:arch-baseline}), and the mixture ratios that their paper does not state, which Appendix~\ref{app:pretrain} describes. The readout settings are our own, and Appendix~\ref{app:metrics} describes the readouts. Settings specific to a variant are given in Appendix~\ref{app:variants}.

\begin{table}[t]
\centering
\footnotesize
\caption{Hyperparameters of the base model, its pretraining, and the readouts.}
\label{tab:hparams}
\begin{tabular}{@{}lp{0.6\linewidth}@{}}
\toprule
Setting & Value \\
\midrule
\multicolumn{2}{@{}l}{Base model} \\
\quad Width $d$ & 384 \\
\quad Layers $N_{\mathrm{layer}}$ & 20 \\
\quad Attention heads & 6, of dimension 64 \\
\quad Feed forward expansion & $4\times$ \\
\quad Patch length $L$ & 16 \\
\quad Window length $T$ & 8192 \\
\quad Quantile levels $K$ & 99 \\
\quad Parameters & about 38M \\
\quad Normalization threshold for $\sigma$ & $10^{-5}$ \\
\addlinespace[3pt]
\multicolumn{2}{@{}l}{Masking} \\
\quad Masked fraction of patches, before the trailing run & $40\%$ \\
\quad Block size $N_{\mathrm{cpm}}$ & 8 patches \\
\quad Trailing masked run & $\mathcal{U}\{0,4N_{\mathrm{cpm}}\}$ timesteps, rounded up to whole patches \\
\addlinespace[3pt]
\multicolumn{2}{@{}l}{Pretraining data} \\
\quad Synthetic probability $p_{\mathrm{syn}}$ & 0.5 \\
\quad KernelSynth to TSMixup weights & 5 to 2 \\
\quad Effective composition & $50\%$ real, $36\%$ KernelSynth, $14\%$ TSMixup \\
\quad Real corpus weights & equal per dataset, 0.01 for datasets with fewer than 100 univariate series \\
\quad KernelSynth pool & 10 million series \\
\quad KernelSynth series length & window length $T$ \\
\quad KernelSynth base kernels per series & 1 to 4 \\
\quad KernelSynth augmentations & piecewise linear amplitude modulation 0.5, quantile censoring 0.5, sparse periodic spikes 0.05 \\
\quad TSMixup series per example & $\mathcal{U}\{1,3\}$ \\
\quad TSMixup length & $\mathcal{U}\{128,8192\}$ \\
\quad TSMixup Dirichlet $\alpha$ & 1.5 \\
\addlinespace[3pt]
\multicolumn{2}{@{}l}{Optimization} \\
\quad Optimizer & AdamW, $\beta_1=0.9$, $\beta_2=0.95$, $\epsilon=10^{-8}$ \\
\quad Peak learning rate & $3\times10^{-4}$ \\
\quad Schedule & 5{,}000 warmup steps, cosine decay to $10^{-5}$ \\
\quad Weight decay & 0.1 \\
\quad Gradient clipping & global norm 1.0 \\
\quad Steps & 100{,}000 \\
\quad Batch size & 2{,}048 univariate series \\
\addlinespace[3pt]
\multicolumn{2}{@{}l}{Classification readout} \\
\quad Classifier & logistic regression, $\ell_2$ penalty with inverse strength $C=1$ \\
\quad Features & standardized with training statistics \\
\quad Solver & L-BFGS, at most 500 iterations \\
\addlinespace[3pt]
\multicolumn{2}{@{}l}{Anomaly detection scorer} \\
\quad Window and stride & 128 and 16 timesteps, window shrunk to at least 64 for short series \\
\quad Neighbors and distance & 3 nearest windows, cosine distance \\
\addlinespace[3pt]
\multicolumn{2}{@{}l}{Long horizon forecasting readout} \\
\quad Lookback and horizons & 512 timesteps, $H\in\{96,192,336,720\}$ \\
\quad Readout & linear map from the concatenated patch embeddings of a channel to $H$ values, shared by all channels or one per channel \\
\quad Learning rate grid & $\{10^{-5},3\cdot10^{-5},10^{-4},3\cdot10^{-4},10^{-3},3\cdot10^{-3}\}$ \\
\quad Weight decay grid & $\{0,10^{-4},10^{-2}\}$ \\
\quad Input dropout grid & $\{0,0.1\}$ \\
\quad Selection & lowest validation MSE \\
\quad Optimizer & AdamW, batch size 512, gradient norm clipped at 5 \\
\quad Epochs and early stopping & at most 100, patience 10, learning rate divided by 10 after 5 epochs without improvement \\
\addlinespace[3pt]
\multicolumn{2}{@{}l}{Zero-shot forecasting} \\
\quad Context length & at most $T$ minus the horizon, 97 GIFT-Eval configurations \\
\quad Quantile levels scored & $0.1,0.2,\dots,0.9$ \\
\bottomrule
\end{tabular}
\end{table}

%% file: appendix/a1_base.tex
\subsection{Base Model}
\label{app:base}
This section gives the details of the base model of Section~\ref{sec:arch-baseline} that the main text leaves out. The training pipeline of \citet{wen2026revisiting} is not public, so we retrain their model and fill in the details that their paper leaves open, with the deviations listed in Appendix~\ref{app:hparams}.

\paragraph{Architecture.} The dimensions of the encoder are listed in Table~\ref{tab:hparams}. The standard block uses LayerNorm, a GELU feed forward layer, learned absolute position embeddings, and attention biases. The modern block is defined in Section~\ref{sec:ablations} and Appendix~\ref{app:variants}. Table~\ref{tab:params} lists the parameter counts by decision.

\paragraph{Input processing.} A series shorter than the window is padded at its end, and its real part is shifted right by fewer than $L$ timesteps so that it ends on a patch boundary and its last real patch is complete, as in Chronos \citep{chronos}. Padded and missing timesteps are set to zero after normalization, which is the mean of the series, and padded patches are excluded from attention and from the loss. To forecast a horizon $H$ at inference, the context is truncated from the left so that the context and the horizon together do not exceed the window length, padded on the left with the series mean to a whole number of patches, $\lceil H/L\rceil$ masked patches are appended after it, the quantile head decodes them in one pass, and the first $H$ steps are kept.

\paragraph{Normalization.} The statistics of \Eqref{eq:stats} use the biased variance, and $\sigma$ is replaced by $1$ when it is at most $10^{-5}$. The stored pair $(\mu,\sigma)$ belongs to the series itself, so \Eqref{eq:invert} returns forecasts to the scale of the series rather than that of the context window.

\paragraph{Masking.} Contiguous Patch Masking divides the real patches of a series into slots of $N_{\mathrm{cpm}}$ consecutive patches and masks randomly chosen slots until about the masked fraction of Table~\ref{tab:hparams} is reached. In addition, a trailing run at the end of the real patches, whose length in timesteps is drawn uniformly from $\{0,\dots,4N_{\mathrm{cpm}}\}$ and rounded up to whole patches, is masked, which biases training toward forecasting. The run is not counted in the masked fraction, so a sample can have more masked patches than that fraction. For a series with $N_{\mathrm{real}}$ real patches, the slot size is reduced to $\min(N_{\mathrm{cpm}},\max(1,\lfloor N_{\mathrm{real}}/4\rfloor))$, and the bound of the trailing run uses $\min(N_{\mathrm{cpm}},\lceil N_{\mathrm{real}}/4\rceil)$ in place of $N_{\mathrm{cpm}}$. Padded patches are never masked.

\paragraph{Quantile head and loss.} The head is a gated residual block that predicts, for every timestep, a base level and $K$ increments, which pass through a softplus, are divided by $K$, and are cumulatively summed onto the base level, so the quantiles never cross. In the implementation, the loss of \Eqref{eq:loss} is averaged over all masked real timesteps of a batch row and multiplied by $2/\sqrt{K}$, a constant that keeps the gradient scale comparable across numbers of quantiles and does not change the minimizer.

%% file: appendix/a2_pretrain.tex
\subsection{Pretraining}
\label{app:pretrain}
This section gives the pretraining data and the optimization, which are shared by all runs except where stated.

\paragraph{Real corpus.} The real corpus is GIFT-Eval-Pretrain \citep{gifteval}, about 4.5 million series and 230 billion observations from seven domains, which is built so that it does not overlap the test data of GIFT-Eval. Appendix~\ref{app:datasets} lists the evaluation benchmarks and reports a check of their overlap with this corpus by dataset name. TSMixup draws on the same collection. In the channel independent models, real series are sampled one channel at a time.

\paragraph{Mixture.} The two level mixture of \Eqref{eq:mixture} gives the effective composition of Table~\ref{tab:hparams}. \citet{wen2026revisiting} do not state the ratio of real to synthetic data or the weight of small datasets, and Table~\ref{tab:hparams} gives the values we use. Within the real corpus, the year and horizon shards of one dataset, for example the \texttt{cmip6}, \texttt{era5}, \texttt{largest}, and \texttt{cif} groups, are merged into a single dataset, so that a dataset with many shards does not dominate. The families built on factored or joint attention draw whole multivariate series and pack their channels into the rows of a batch (Section~\ref{sec:ablations}).

\paragraph{KernelSynth.} KernelSynth series are sampled once from Gaussian process priors, as a fixed pool of 10 million series that is read during training. Each series is a draw from $\mathrm{GP}(0,k)$ on a grid of the window length, where $k$ combines 1 to 4 base kernels from the periodic, RBF, rational quadratic, and piecewise polynomial families with random sums and products. Length scales are log uniform between 0.01 and 10, or between 0.1 and 10 for periodic kernels, and the period of a periodic kernel is either calendar aligned or uniformly random. Each series then receives the augmentations of TiRex \citep{auer2025tirex}, applied independently, namely a piecewise linear amplitude modulation, quantile censoring, and sparse periodic spikes, with the probabilities of Table~\ref{tab:hparams}.

\paragraph{TSMixup.} TSMixup examples are generated during training by mixing real series of GIFT-Eval-Pretrain, each dataset weighted by its number of univariate series. For each example we draw a number of series and a length, take that many univariate slices of that length, rescale each by its mean absolute value, and combine them with weights from a symmetric Dirichlet distribution (Table~\ref{tab:hparams}). A mixture shorter than the window is padded on the right, and the padding is treated as missing.

\paragraph{Optimization.} All runs use the optimizer and schedule of Table~\ref{tab:hparams}. The batch holds 2{,}048 univariate series, with every channel counted as one series, and the families that mix channels pack the channels of several series into one row. The optimizer, schedule, batch size, and number of steps are identical across all comparisons, so that no comparison is confounded by optimization or training length. The one exception is gradient clipping, which is disabled for the I-JEPA and SIGReg setups of the objective family.

%% file: appendix/a3_variants.tex
\subsection{Variant Definitions}
\label{app:variants}
This section defines every variant of each design decision of Section~\ref{sec:ablations}, with notation as in Sections~\ref{sec:arch-baseline} and~\ref{sec:ablations}. Within each family only the stated component changes, and everything else is held fixed at the starting model of the family, whose remaining settings are those of Appendices~\ref{app:hparams}, \ref{app:base}, and~\ref{app:pretrain}. Later families start from models that carry choices of earlier ones, and a decision brings the changes it requires with it. The starting model is stated at the head of each paragraph.

\paragraph{Tokenizer.} The starting model is the base model, and only the first stage of the tokenizer changes, at a fixed patch length. Writing $\mathbf{u}_i=\bar{\mathbf{p}}_i\odot(\mathbf{1}-\mathbf{m}_i)$ for the patch with its masked timesteps set to zero (Section~\ref{sec:arch-baseline}), each first stage maps $\mathbf{u}_i$ to $\mathbb{R}^{d}$ per patch, so that the patch count $N=T/L$ is unchanged:
\begin{itemize}[leftmargin=1.4em,itemsep=1pt,topsep=2pt]
  \item \textbf{Linear projection} (base): $\mathbf{W}\mathbf{u}_i$ with $\mathbf{W}\in\mathbb{R}^{d\times L}$ and no bias, as in \Eqref{eq:tokenizer}.
  \item \textbf{Strided TCN}: 4 residual blocks of dilated one dimensional convolutions \citep{bai2018tcn} with kernel 16 and dilations 1, 2, 4, and 8, the first with stride $L$, so that the output has one vector per patch.
  \item \textbf{Pooled TCN}: 4 residual blocks of the same kind with kernel 7, dilations 1, 2, 4, and 8, and width $d$, applied at stride one over the whole series, followed by average pooling over the $L$ timesteps of each patch.
  \item \textbf{wav2vec style}: $\log_2 L=4$ strided convolutions in the style of wav2vec 2.0 \citep{baevski2020wav2vec2}, with kernel 4 in the first and kernel 3 in the others and stride 2, each followed by a GELU and the first also by group normalization, and then a linear map to $\mathbb{R}^{d}$ and layer normalization.
  \item \textbf{Informer style}: a single one dimensional convolution with kernel 3 and stride 1, as in the token embedding of Informer \citep{informer2021}, followed by average pooling over each patch.
  \item \textbf{FITS style}: the real FFT of each patch, whose real and imaginary parts at all $L/2+1$ frequencies are mapped to $\mathbb{R}^{d}$ by one linear layer \citep{xu2024fits}.
\end{itemize}
The output of every first stage passes through the same gated residual block of \Eqref{eq:tokenizer}.

\paragraph{Block.} The starting model is the base model. The block comparison replaces the LayerNorm, GELU feed forward layer, learned absolute position embeddings, attention biases, and standard initialization of the standard block by RMSNorm, a SwiGLU feed forward layer, rotary embeddings on queries and keys, $\ell_2$ normalization of queries and keys, no attention biases, and depth scaled initialization, all together. The position encoding comparison holds every other component at the setting of the starting model and replaces the learned absolute embeddings with rotary embeddings, which apply a position dependent rotation $R_i$ to queries and keys, $\langle R_i\mathbf{q}_i, R_j\mathbf{k}_j\rangle$, with a Time2Vec encoding of the patch index, $\mathbf{v}(i)=[\omega_0 i+b_0,\ \sin(\omega_1 i+b_1),\dots,\sin(\omega_{d-1} i+b_{d-1})]\in\mathbb{R}^{d}$ with learned frequencies $\omega_j$ and phases $b_j$ \citep{kazemi2019time2vec}, added to $\mathbf{h}_i$, or with both, where Time2Vec is added to the tokens and rotary is applied to queries and keys. In the modern block with the strided TCN, Time2Vec replaces rotary.

\paragraph{Attention support.} The starting model has the modern block and the strided TCN. The variants that mix channels are trained on real series sampled with all of their channels, and they are implemented as follows.
\begin{itemize}[leftmargin=1.4em,itemsep=1pt,topsep=2pt]
  \item \textbf{Channel independent} (base): channels are separate rows in the batch.
  \item \textbf{Joint}: channels of several series are packed into one row, and a group mask $\mathbb{1}[\,\mathrm{grp}(c)=\mathrm{grp}(c')\,]$ blocks attention between tokens of different series.
  \item \textbf{Factored}: each block has a time sublayer and then a channel sublayer, each with its own normalization and residual connection, before the feed forward layer, with the same packing and group mask. The channel sublayers add parameters (Table~\ref{tab:params}).
  \item \textbf{Factored in separate layers}: the 21 layers follow a repeating pattern of two time layers and one channel layer, following Toto \citep{toto}, each layer with its own normalization and feed forward layer, and with the same packing and group mask.
\end{itemize}

\paragraph{Objective.} The starting model has the modern block, the strided TCN, and factored attention, and every variant keeps masked reconstruction and adds an auxiliary term (Section~\ref{sec:ablations}). We also ran reconstruction with a predictor attached (context only or full sequence, with the standard block) and a latent variant without a predictor, which are not reported in Section~\ref{sec:results}.
\begin{itemize}[leftmargin=1.4em,itemsep=1pt,topsep=2pt]
  \item \textbf{Reconstruction} (base): $\lambda=0$.
  \item \textbf{I-JEPA} \citep{assran2023ijepa}: With reconstruction through the predictor, $\mathcal{L}_{\mathrm{rec}}$ is backpropagated into the predictor and the encoder. With a detached head ($\lambda=1$), the head is trained on $\operatorname{sg}[P_\omega(\mathbf{Z})]$, so only $\mathcal{L}_{\mathrm{aux}}$ shapes the encoder. The encoder has 8 layers and the predictor 12 layers of width 384, training uses no gradient clipping, and $\lambda\in\{0.01,0.1,0.3,1\}$ with the head through the predictor and $\lambda=1$ with the detached head.
  \item \textbf{data2vec}: each of the top 12 layers of the teacher is instance normalized over the patches before averaging, as in the official data2vec configurations. The student receives the masked tokens $\mathbf{E}$, the teacher receives the unmasked input, and a linear projection of width $d$ maps $\mathbf{Z}$ to the target space. The weight is $\lambda=0.3$, the momentum of the teacher rises from 0.999 to 0.9999 over the 100{,}000 steps, and the loss is scaled by $1/\sqrt{d}$.
  \item \textbf{SIGReg}: the prediction term has weight $\lambda=0.3$ and the regularizer weight 0.1, with the same encoder, predictor, and absence of gradient clipping as the I-JEPA variant.
  \item \textbf{Next latent}: the dynamics network $D_\xi$ is a layer normalization followed by a three layer GELU MLP with a residual connection. The term is averaged over pairs of real patches, with a horizon of one patch, and $\lambda\in\{0.1,0.3,1\}$.
\end{itemize}
The predictor is deep, as in masked autoencoders \citep{he2022mae}, where a deeper decoder keeps the computation specific to pretraining out of the encoder. The trainable parameter count of these setups is close to that of the reconstruction model with factored attention.

\paragraph{Synthetic generator.} The starting model has the modern block, the strided TCN, and factored attention, and only the generator $\mathcal{G}$ of the mixture of \Eqref{eq:mixture} changes, with $p_{\mathrm{syn}}=0.5$ fixed (Appendix~\ref{app:pretrain}). All models in this family, including the one that keeps KernelSynth and TSMixup, are trained with factored attention on batches of multivariate series.
\begin{itemize}[leftmargin=1.4em,itemsep=1pt,topsep=2pt]
  \item \textbf{ApolloPFN added to KernelSynth and TSMixup}: a third component with weight 3 next to the weights 5 and 2 of KernelSynth and TSMixup, with 20 to 150 nodes and 2 to 64 channels. With fixed noise the roots come from KernelSynth and TSMixup and the noise has standard deviation 0.05. With proportional noise the noise is 0.05 relative to the signal. With sinusoidal roots the roots are sinusoids and the noise is fixed.
  \item \textbf{ApolloPFN only}: the only synthetic component. With roots from KernelSynth and TSMixup it has 1 to 64 channels. The multigraph prior has at most 16 channels, up to 4 graphs per sample, and the augmentations of KernelSynth. Its variants make every channel independent, draw a heavier tailed number of channels with at most 32, a single graph, and no noise, or draw the roots from KernelSynth only and keep TSMixup as a separate univariate component.
  \item \textbf{TimePFN added to KernelSynth and TSMixup}: linear coregionalization as a third component, with weight 3 and 2 to 64 channels.
\end{itemize}

\paragraph{Parameter counts.} Table~\ref{tab:params} reports the total parameter count by decision. Capacity changes in four families. The tokenizers range from 37M to 44M parameters. The modern block has about 12M more parameters than the standard block, because its SwiGLU feed forward layer has three weight matrices rather than two. The factored encoder adds about 12M parameters for its channel sublayers, whereas joint attention adds none, since it changes only the attention mask and data layout. The objective family adds a predictor and, for I-JEPA and data2vec, a moving average target encoder, which is counted in the total but not trained by gradient descent, so the trainable count stays near 62M. The I-JEPA and SIGReg setups use an encoder of 8 layers and a predictor of 12 layers instead of an encoder of 20 layers. We do not match the parameter counts of these setups and read the objective family as a comparison of complete setups (Section~\ref{sec:ablations}).

\begin{table}[t]
\centering
\footnotesize
\caption{Total parameter count in millions by decision, with the trainable count in parentheses where it differs. Variants without a row of their own have the count of the row above them or of the starting model of their decision.}
\label{tab:params}
\begin{tabular}{@{}l>{\raggedright\arraybackslash}p{0.6\linewidth}c@{}}
\toprule
Decision & Configuration & Parameters (M) \\
\midrule
Base model & linear projection, standard block (base) & $\approx 38$ \\
Tokenizer & strided TCN, pooled TCN, wav2vec style, Informer style, FITS style & 37--44 \\
Block & modern block & $\approx 49$--$50$ \\
Attention support & joint & 50 \\
 & factored & 62 \\
Objective & reconstruction (base) & 62 \\
 & I-JEPA through the predictor and with detached head & 87 (62) \\
 & data2vec & 121 (62) \\
 & SIGReg & 62 \\
 & next latent & 63 \\
Synthetic generator & all generators & 62 \\
\bottomrule
\end{tabular}
\end{table}

%% file: appendix/a4_eval.tex
\subsection{Evaluation Protocol}
\label{app:eval}
\subsubsection{Protocol and Metrics}
\label{app:metrics}
This section gives the settings of the evaluation of Section~\ref{sec:setup}, which are the same for every model. All models are evaluated with a frozen encoder and the same readouts: a logistic regression for classification, a $k$ nearest neighbor scorer that is not trained for anomaly detection, a linear map for long horizon forecasting, and the quantile head of the model for zero-shot forecasting. Embeddings $\mathbf{Z}$ are taken from the last layer of the encoder. For the I-JEPA and SIGReg setups this is the last layer of the 8 layer encoder, which for I-JEPA is the moving average target encoder, and for data2vec it is the student. No hyperparameter of a readout is tuned on test data. The hyperparameters of the long horizon readout are chosen on the validation split, and those of the other readouts are fixed.

\paragraph{Classification.} Series are loaded with their standard train and test splits, using the equal length versions of the datasets whose series have unequal lengths. Each series is standardized per channel with its own mean and population standard deviation and passed through $\operatorname{asinh}$ (\Eqref{eq:asinh}), and it is embedded at its own length. With $\mathbf{z}_{c,i}$ the embedding of patch $i$ of channel $c$, the feature vector is
\begin{equation*}
  \mathbf{f}=\big[\bar{\mathbf{z}}_1;\dots;\bar{\mathbf{z}}_C\big]\in\mathbb{R}^{Cd},\qquad \bar{\mathbf{z}}_c=\frac{1}{N}\sum_{i=1}^{N}\mathbf{z}_{c,i},
\end{equation*}
which reduces to $\bar{\mathbf{z}}_1\in\mathbb{R}^{d}$ for UCR. The readout is a logistic regression with an $\ell_2$ penalty of inverse strength $C=1$, fit with L-BFGS for at most 500 iterations on features standardized with training statistics. On a dataset with test labels $\{y_n\}_{n=1}^{N_{\mathrm{test}}}$ and predictions $\{\hat y_n\}$, accuracy is $\frac{1}{N_{\mathrm{test}}}\sum_{n}\mathbb{1}\{\hat y_n=y_n\}$, and we report its unweighted mean over the datasets of an archive.

\paragraph{Anomaly detection.} Each series of the TSB-AD evaluation split is cut into windows of 128 timesteps with stride 16. For short series the window is shrunk, to no fewer than 64 timesteps, so that the series yields at least 10 windows. Each window is normalized on its own and embedded, and its embedding is the mean of $\mathbf{Z}$ over tokens and channels. The reference set consists of all windows that lie in the training portion of the series, before the boundary given by TSB-AD, and, as in TSB-AD, it is assumed to be free of anomalies and is not filtered. The score of a window is its mean cosine distance to its 3 nearest reference windows. The window length, the stride, and the number of neighbors were chosen for the base model and are kept for every model, since tuning them for each model would be too expensive. The score $s_t$ of a timestep is the mean score of the windows that cover it, scaled to the unit interval per series. As in TSB-AD, scores and labels cover the whole series, including its training portion, so a window of the training portion is among its own neighbors. VUS-PR \citep{paparrizos2022vus} builds precision recall curves in which each labeled anomaly range is extended by a buffer of width $\ell$, and averages the area under them over $\ell\in[0,\ell_{\max}]$,
\begin{equation*}
  \mathrm{VUS\text{-}PR}=\frac{1}{\ell_{\max}}\int_{0}^{\ell_{\max}}\mathrm{AUC\text{-}PR}(\ell)\,d\ell .
\end{equation*}
We use the TSB-AD implementation, with $\ell_{\max}$ set per series from its estimated period (125 when no period is found) and $\min(250,\max(\lvert\mathbf{x}\rvert/4,50))$ thresholds, where $\lvert\mathbf{x}\rvert$ is the length of the series. Series shorter than 64 timesteps and series whose labels are all normal or all anomalous are excluded, and VUS-PR is averaged over the remaining series of each split.

\paragraph{Long horizon forecasting.} ETT is split chronologically into 12, 4, and 4 months for training, validation, and test, and Weather into $70\%$, $10\%$, and $20\%$. Every channel is standardized with training statistics. The lookback window has 512 timesteps. For each horizon $H$, the readout is a linear map $\mathbb{R}^{32d}\to\mathbb{R}^{H}$ applied to the concatenated embeddings of the 32 patches of the lookback window of a channel. Its output is multiplied by the standard deviation of the lookback window and shifted by its mean. Two forms are fit: one map shared by all channels, with its configuration chosen for each dataset and horizon, and one map per channel, with its configuration chosen for each channel. The configuration is a learning rate in $\{10^{-5},3\cdot10^{-5},10^{-4},3\cdot10^{-4},10^{-3},3\cdot10^{-3}\}$, a weight decay in $\{0,10^{-4},10^{-2}\}$, and an input dropout in $\{0,0.1\}$, each chosen by validation MSE. For each dataset we keep the form with the lower validation MSE averaged over the four horizons, which is the shared map on the four ETT datasets for most models and the per channel map on Weather. The readout is trained with AdamW (batch size 512, gradient norm clipped at 5) for at most 100 epochs, with the learning rate reduced by a factor of 10 after 5 epochs without improvement and early stopping after 10 epochs without improvement of the validation MSE. On the test windows,
\begin{equation*}
  \mathrm{MSE}=\frac{1}{HC}\sum_{h=1}^{H}\sum_{c=1}^{C}\big(y_{h,c}-\hat y_{h,c}\big)^2 ,
\end{equation*}
in the standardized scale, averaged over $H\in\{96,192,336,720\}$ and then over the five datasets.

\paragraph{Zero-shot forecasting.} For a configuration with horizon $H$, the context is prepared and followed by $\lceil H/L\rceil$ masked patches as in Appendix~\ref{app:base}, the quantile head decodes them, the first $H$ predicted steps are kept, and missing context values are filled with the mean of the series. CRPS is estimated from the levels $\tau_k\in\{0.1,\dots,0.9\}$ of $\mathcal{Q}$ by the mean weighted quantile loss of GIFT-Eval,
\begin{equation*}
  \widehat{\mathrm{CRPS}}=\frac{1}{9}\sum_{k=1}^{9}\frac{2\sum_{h,c}\rho_{\tau_k}\big(y_{h,c}-\hat q^{(\tau_k)}_{h,c}\big)}{\sum_{h,c}\lvert y_{h,c}\rvert},
\end{equation*}
with $\rho_\tau$ as in \Eqref{eq:loss}, and MASE is computed from the median. For each of the 97 configurations, both are divided by the score of seasonal naive, and we report the geometric mean of these ratios over configurations, as in the public leaderboard.

\paragraph{Uncertainty.} A difference $\Delta$ between a variant and the model it modifies is uncertain because each score is a mean over a finite set of units, the datasets of UCR and UEA, the series of TSB-AD, the dataset and horizon pairs of long horizon forecasting, and the configurations of GIFT-Eval, so it estimates the score on a larger population with an error. We estimate this with a paired bootstrap \citep{efron1993bootstrap,agarwal2021deep}: the units are resampled with replacement, with the same draw for both models, and $\Delta$ is recomputed $10\,000$ times, which gives its standard error $\mathrm{SE}_{\mathrm{eval}}$. For long horizon forecasting we resample the five datasets, each with its four horizons. CRPS differences are the mean log ratio over configurations and MSE differences the ratio of the aggregates, both reported in percent. A change counts as better or worse when
\begin{equation*}
  |\Delta|>t_{0.975,\nu}\,\mathrm{SE}_{\mathrm{eval}},
\end{equation*}
with $\nu$ the number of units minus one. The median threshold is $0.007$ on UCR and $0.015$ on UEA in accuracy, $0.018$ on TSB-AD-U and $0.018$ on TSB-AD-M in VUS-PR, and $2.1\%$ in MSE and $6.0\%$ in CRPS. A difference below the threshold is not evidence that the true effect is zero.

\paragraph{Seed variation.} The threshold above reflects the finite size of the benchmarks, not the variation between training seeds. To gauge the latter we retrained the base model with a second seed, which changes the initialization and the order of the data. Across this rerun the scores moved by at most $0.007$ in accuracy, $0.023$ in VUS-PR, and $1.6\%$ in CRPS and MSE, the same order as the thresholds above. Retraining every configuration with a second seed was not feasible at this compute budget, so we report the seed variation of the base model as a reference rather than fold it into each threshold.

\subsubsection{Datasets}
\label{app:datasets}
All benchmarks use their standard public splits except where stated.
\begin{itemize}[leftmargin=1.4em,itemsep=1pt,topsep=2pt]
    \item \textbf{UCR} \citep{ucrarchive2019}: all 128 univariate datasets.
    \item \textbf{UEA} \citep{uea}: the 27 multivariate datasets used by MantisV2 \citep{feofanov2026mantisv2}, which are the 30 datasets of the archive without AtrialFibrillation, PenDigits, and StandWalkJump. The training and test sets of InsectWingbeat are each subsampled to 1000 series with a fixed seed.
    \item \textbf{TSB-AD} \citep{tsbad}: the evaluation lists of TSB-AD-U (350 univariate series) and TSB-AD-M (180 multivariate series), with the train and test boundary encoded in each file name.
    \item \textbf{Long horizon forecasting}: ETTh1, ETTh2, ETTm1, ETTm2 \citep{informer2021} (7 channels) and Weather \citep{autoformer2021} (21 channels), with lookback 512 and horizons $\{96,192,336,720\}$.
    \item \textbf{GIFT-Eval} \citep{gifteval}: the 97 test configurations, which are 55 at short term and 21 datasets each at medium and long term, scored zero-shot. GIFT-Eval-Pretrain, which we use for pretraining, is constructed to exclude the test data.
\end{itemize}
Comparing dataset names, we find no ETT, Weather, UCR, UEA, or TSB-AD source in GIFT-Eval-Pretrain, and its weather collections are not the Weather of \citet{autoformer2021}. This check is by name only.

%% file: appendix/a5_results.tex
\subsection{Additional Results}
\label{app:results}
This section gives the values behind the results figures (Appendix~\ref{app:fulltables}), a test of the normalization statistics (Appendix~\ref{app:stats}), the agreement between metrics (Appendix~\ref{app:agreement}), and the sources of the published results of Figure~\ref{fig:best} (Appendix~\ref{app:baselines}).
\input{appendix/a5_tables.tex}
\subsubsection{Normalization Statistics}
\label{app:stats}
We test whether the mean $\mu_c$ and standard deviation $\sigma_c$ that instance normalization removes from each channel add information by appending $[\operatorname{asinh}\mu_c,\ \log\max(\sigma_c,10^{-5})]$, computed on the raw series as in the normalizer, to $\bar{\mathbf{z}}_c$ for every channel, with the readout unchanged. With the statistics only, the same readout reaches $0.542$ on UEA and $0.383$ on UCR. Appending them raises UEA accuracy for every variant of Section~\ref{sec:results}, by $0.002$ to $0.022$, most for the next latent variants, which have the lowest accuracy, and changes UCR accuracy by at most $0.006$. It changes the order of two variants of the same decision only where they differ by at most $0.003$, so the observations of Section~\ref{sec:results} do not depend on it. For the base model, averaging the channel embeddings instead of concatenating them gives $0.633$ on UEA, against $0.696$.

\subsubsection{Agreement between Metrics}
\label{app:agreement}
\begin{figure}[!htb]
\centering
\includegraphics[width=0.6\linewidth]{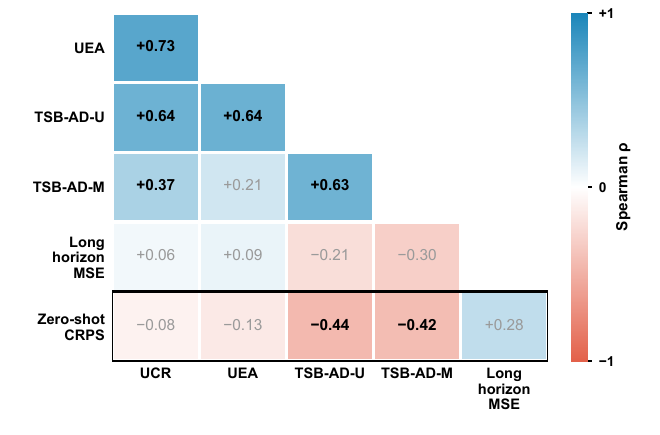}
\caption{Spearman correlation between the improvements of each pair of metrics over the changes of Section~\ref{sec:results}. Positive values mean that the two metrics improve together, and gray cells have $|\rho|<0.33$ ($p>0.05$). The outlined row is zero-shot CRPS.}
\label{fig:agreement}
\end{figure}

Figure~\ref{fig:agreement} gives the Spearman correlation between the improvements in each pair of metrics over the changes of Section~\ref{sec:results}, each measured against the model it modifies. A change that helps one embedding benchmark tends to help the others, whereas its effect on zero-shot CRPS is unrelated to its effect on classification and opposite to its effect on anomaly detection. The changes are not independent, since many share a parent, and the correlation between CRPS and TSB-AD-U weakens to $-0.32$ ($p=0.11$) without the objective changes and to $-0.28$ ($p=0.14$) without the six runs of the 8 layer encoder.

\subsubsection{Comparison with Published Results}
\label{app:baselines}
Figure~\ref{fig:best} places the base model and the best variant of the study next to published results on each benchmark. We include only results obtained without fine tuning and with a paper that describes the method, and the same models on the two classification archives and on the two anomaly detection splits. None was rerun by us, and we list where each number comes from and how its setup differs from ours.
\begin{itemize}[leftmargin=1.4em,itemsep=1pt,topsep=2pt]
  \item \textbf{Classification}. The frozen encoders evaluated by \citet{feofanov2026mantisv2} with a logistic regression on standardized features (their Tables 11 to 13): MantisV2 \citep{feofanov2026mantisv2}, TiConvNext and TiViT-H \citep{roschmann2025tivit}, Chronos-2 \citep{chronos2}, TiRex \citep{auer2025tirex}, MOMENT \citep{moment}, and NuTime \citep{lin2024nutime}, together with Catch22+ \citep{lubba2019catch22} features and the tabular in-context classifier TabPFN \citep{hollmann2025tabpfn}, which reads the raw series. The datasets and the classifier are the same as ours, its regularization strength included, but each encoder is read at an intermediate layer chosen on UCR, and MantisV2 concatenates its class token with the mean token. We exclude the self-ensembled, fused, and fine tuned variants of \citeauthor{feofanov2026mantisv2}.
  \item \textbf{Anomaly detection}. Detectors with results on both splits of TSB-AD \citep{tsbad}: from TSB-AD, PCA, USAD \citep{audibert2020usad}, KMeansAD, and CNN \citep{munir2019deepant}, and from the methods added to its leaderboard since, those with a paper, Time-RCD \citep{lan2026timercd} and TSPulse \citep{ekambaram2026tspulse}, which are pretrained and applied zero-shot, and STREAM-VAE \citep{streamvae}, MMPAD \citep{yeh2026mmpad}, AxonAD \citep{axonad}, and xLSTMAD \citep{xlstmad}. Except Time-RCD and TSPulse, all are fit on each series with their own preprocessing and hyperparameters, and on TSB-AD-U PCA is applied to subsequences. TSPulse selects one of its output heads per dataset family on the tuning split. We averaged the per series VUS-PR released with TSB-AD over the evaluation series of each split, which reproduces the leaderboard. The TSB-AD averages include every series of a split, whereas ours exclude the series that meet the exclusion rules of Appendix~\ref{app:metrics}.
  \item \textbf{Long horizon forecasting}. Linear probes with our protocol: a frozen encoder, a lookback of 512, a linear head on the embeddings of the whole lookback window, the same five datasets and four horizons, and MSE averaged over the horizons and then the datasets. MOMENT\textsubscript{LP} \citep{moment} reads all patch embeddings of the frozen MOMENT-large encoder, about 385M parameters, with one head shared by all channels, as ours does. PatchTST\textsubscript{LP} \citep{nie2023patchtst} pretrains PatchTST on each dataset and reads all of its patch embeddings (their Table 12). CHARM\textsubscript{LP} \citep{dutta2026giving} reads the embeddings of all timesteps with one head per channel, with its learning rate and weight decay tuned for each dataset, channel, and horizon.
  \item \textbf{Zero-shot forecasting}. Models compared by \citet{wen2026revisiting}: their released model (PatchTST-FM), Chronos-2 and its variant trained only on synthetic data \citep{chronos2}, Timer-S1 \citep{timers1}, TiRex \citep{auer2025tirex}, TimesFM-2.5 \citep{timesfm}, FlowState \citep{graf2026flowstate}, Moirai-2 \citep{liu2025moirai2}, Toto \citep{toto}, and TabPFN-TS \citep{hoo2025tabpfnts}. We computed their CRPS and MASE from the per configuration results of the GIFT-Eval leaderboard with the aggregation of Appendix~\ref{app:metrics}, which reproduces the values that \citeauthor{wen2026revisiting} report for these models, except the MASE of PatchTST-FM (0.707 against their 0.712). We keep their set of models, although later releases score higher, for example the second release of PatchTST-FM with CRPS 0.467. Chronos-2, Timer-S1, and Moirai-2 are listed as pretrained rather than zero-shot, because they are trained on the training split of GIFT-Eval. None is marked as having seen the test data. PatchTST-FM is pretrained on GIFT-Eval-Pretrain with KernelSynth and TSMixup series, as our models are, and the other models on corpora different from ours.
\end{itemize}
\FloatBarrier

%% file: appendix/a5_tables.tex
\subsubsection{Values of the Results Figures}
\label{app:fulltables}
Tables~\ref{tab:tok}--\ref{tab:gen} give the values behind Figures~\ref{fig:tok}--\ref{fig:gen}. Each bar of a figure is the change of a row from the first row of its table, or of its group in Tables~\ref{tab:block} and~\ref{tab:pe}.

\newcommand{\resultstable}[3]{%
\begin{table}[!ht]
\centering
\footnotesize
\caption{#2}
\label{#1}
\begin{tabular}{@{}lcccccc@{}}
\toprule
 & \multicolumn{2}{c}{Classification $\uparrow$} & \multicolumn{2}{c}{VUS-PR $\uparrow$} & Long horizon $\downarrow$ & Zero-shot $\downarrow$ \\
\cmidrule(lr){2-3}\cmidrule(lr){4-5}\cmidrule(lr){6-6}\cmidrule(lr){7-7}
Variant & UCR & UEA & TSB-AD-U & TSB-AD-M & MSE & CRPS \\
\midrule
#3
\bottomrule
\end{tabular}
\end{table}}

\paragraph{Tokenizer $e_\phi$.} Table~\ref{tab:tok} gives the six tokenizers in the base model, with the linear projection as the reference.

\resultstable{tab:tok}{Tokenizer $e_\phi$, starting from the base model. Values behind Figure~\ref{fig:tok}.}{
linear projection (base) & 0.782 & 0.696 & 0.487 & 0.372 & 0.339 & 0.531 \\
strided TCN & 0.789 & 0.695 & 0.480 & 0.395 & 0.334 & 0.534 \\
pooled TCN & 0.824 & 0.721 & 0.539 & 0.395 & 0.341 & 0.542 \\
wav2vec style & 0.792 & 0.699 & 0.523 & 0.397 & 0.337 & 0.551 \\
Informer style & 0.766 & 0.668 & 0.459 & 0.391 & 0.344 & 0.568 \\
FITS style & 0.778 & 0.688 & 0.493 & 0.379 & 0.337 & 0.537 \\
}

\paragraph{Block $\mathcal{B}$.} Table~\ref{tab:block} compares the standard and the modern block with the linear projection and with the strided TCN. It adds rotary embeddings in the standard block with the strided TCN, which separates the position encoding from the other changes of the modern block.

\resultstable{tab:block}{Block $\mathcal{B}$, starting from the base model, with two tokenizers. Values behind Figure~\ref{fig:block}.}{
\multicolumn{7}{@{}l}{linear projection} \\
\quad standard block & 0.782 & 0.696 & 0.487 & 0.372 & 0.339 & 0.531 \\
\quad modern block & 0.784 & 0.689 & 0.451 & 0.374 & 0.340 & 0.522 \\
\addlinespace[1pt]
\multicolumn{7}{@{}l}{strided TCN} \\
\quad standard block & 0.789 & 0.695 & 0.480 & 0.395 & 0.334 & 0.534 \\
\quad standard block, rotary & 0.801 & 0.704 & 0.492 & 0.388 & 0.337 & 0.500 \\
\quad modern block & 0.792 & 0.686 & 0.458 & 0.384 & 0.340 & 0.497 \\
}

\paragraph{Position encoding.} Table~\ref{tab:pe} lists groups of models that differ only in the position encoding, with the learned absolute embeddings as the reference of each group, and each group names its tokenizer and block.

\resultstable{tab:pe}{Position encoding, in groups of models with the same tokenizer and block. Values behind Figure~\ref{fig:pe}.}{
\multicolumn{7}{@{}l}{linear projection, standard block} \\
\quad learned absolute & 0.782 & 0.696 & 0.487 & 0.372 & 0.339 & 0.531 \\
\quad rotary & 0.772 & 0.692 & 0.472 & 0.380 & 0.338 & 0.627 \\
\addlinespace[1pt]
\multicolumn{7}{@{}l}{strided TCN, standard block} \\
\quad learned absolute & 0.789 & 0.695 & 0.480 & 0.395 & 0.334 & 0.534 \\
\quad rotary & 0.801 & 0.704 & 0.492 & 0.388 & 0.337 & 0.500 \\
\quad Time2Vec & 0.788 & 0.690 & 0.486 & 0.411 & 0.342 & 0.518 \\
\quad rotary and Time2Vec & 0.798 & 0.695 & 0.488 & 0.407 & 0.341 & 0.705 \\
\addlinespace[1pt]
\multicolumn{7}{@{}l}{pooled TCN, standard block} \\
\quad learned absolute & 0.824 & 0.721 & 0.539 & 0.395 & 0.341 & 0.542 \\
\quad rotary & 0.827 & 0.725 & 0.544 & 0.389 & 0.342 & 0.570 \\
\addlinespace[1pt]
\multicolumn{7}{@{}l}{wav2vec style, standard block} \\
\quad learned absolute & 0.792 & 0.699 & 0.523 & 0.397 & 0.337 & 0.551 \\
\quad rotary & 0.804 & 0.707 & 0.530 & 0.390 & 0.339 & 0.525 \\
\addlinespace[1pt]
\multicolumn{7}{@{}l}{strided TCN, modern block} \\
\quad rotary & 0.792 & 0.686 & 0.458 & 0.384 & 0.340 & 0.497 \\
\quad Time2Vec & 0.795 & 0.682 & 0.506 & 0.413 & 0.342 & 0.709 \\
}

\paragraph{Attention support $\mathcal{A}$.} Table~\ref{tab:attn} starts from the modern block with the strided TCN, with channel independent as the reference. The variants that mix channels are trained on real series with all of their channels (Appendix~\ref{app:variants}).

\resultstable{tab:attn}{Attention support $\mathcal{A}$, starting from the modern block with the strided TCN. Values behind Figure~\ref{fig:attn}.}{
channel independent (base) & 0.792 & 0.686 & 0.458 & 0.384 & 0.340 & 0.497 \\
joint & 0.795 & 0.689 & 0.489 & 0.399 & 0.352 & 0.644 \\
factored & 0.784 & 0.683 & 0.456 & 0.397 & 0.349 & 0.491 \\
factored in separate layers (21 layers) & 0.779 & 0.687 & 0.463 & 0.413 & 0.344 & 0.489 \\
}

\paragraph{Objective $\mathcal{L}$.} Table~\ref{tab:obj} starts from factored attention, with reconstruction as the reference. The I-JEPA and SIGReg setups use an encoder of 8 layers and a predictor of 12 layers (Section~\ref{sec:ablations}), which changes the network as well as the loss.

\resultstable{tab:obj}{Objective $\mathcal{L}=\mathcal{L}_{\mathrm{rec}}+\lambda\mathcal{L}_{\mathrm{aux}}$, starting from factored attention. Values behind Figure~\ref{fig:obj}.}{
reconstruction (base) & 0.784 & 0.683 & 0.456 & 0.397 & 0.349 & 0.491 \\
\multicolumn{7}{@{}l}{I-JEPA through the predictor} \\
\quad $\lambda=0.01$ & 0.811 & 0.703 & 0.524 & 0.432 & 0.398 & 0.571 \\
\quad $\lambda=0.1$ & 0.810 & 0.707 & 0.526 & 0.434 & 0.404 & 0.563 \\
\quad $\lambda=0.3$ & 0.814 & 0.709 & 0.523 & 0.420 & 0.404 & 0.594 \\
\quad $\lambda=1$ & 0.807 & 0.703 & 0.537 & 0.424 & 0.385 & 0.578 \\
\addlinespace[1pt]
\multicolumn{7}{@{}l}{I-JEPA with detached head} \\
\quad $\lambda=1$ & 0.743 & 0.655 & 0.456 & 0.403 & 0.402 & 0.933 \\
\addlinespace[1pt]
\multicolumn{7}{@{}l}{data2vec} \\
\quad $\lambda=0.3$ & 0.787 & 0.689 & 0.312 & 0.384 & 0.334 & 0.528 \\
\addlinespace[1pt]
\multicolumn{7}{@{}l}{SIGReg} \\
\quad $\lambda=0.3$ & 0.765 & 0.689 & 0.501 & 0.395 & 0.390 & 0.730 \\
\addlinespace[1pt]
\multicolumn{7}{@{}l}{next latent} \\
\quad $\lambda=0.1$ & 0.763 & 0.643 & 0.174 & 0.204 & 0.387 & 0.491 \\
\quad $\lambda=0.3$ & 0.774 & 0.659 & 0.359 & 0.362 & 0.344 & 0.480 \\
\quad $\lambda=1$ & 0.733 & 0.609 & 0.234 & 0.324 & 0.408 & 0.497 \\
}

\paragraph{Synthetic generator $\mathcal{G}$.} Table~\ref{tab:gen} starts from factored attention, with KernelSynth and TSMixup as the reference, and every generator is trained with factored attention on batches of multivariate series.

\resultstable{tab:gen}{Synthetic generator $\mathcal{G}$, starting from factored attention with $p_{\mathrm{syn}}=0.5$. Values behind Figure~\ref{fig:gen}.}{
KernelSynth and TSMixup (base) & 0.784 & 0.683 & 0.456 & 0.397 & 0.349 & 0.491 \\
\multicolumn{7}{@{}l}{ApolloPFN added to KernelSynth and TSMixup} \\
\quad fixed noise & 0.792 & 0.691 & 0.475 & 0.396 & 0.343 & 0.492 \\
\quad proportional noise & 0.790 & 0.694 & 0.431 & 0.387 & 0.344 & 0.491 \\
\quad sinusoidal roots & 0.788 & 0.687 & 0.466 & 0.403 & 0.344 & 0.504 \\
\addlinespace[1pt]
\multicolumn{7}{@{}l}{ApolloPFN only} \\
\quad roots from KernelSynth and TSMixup & 0.799 & 0.686 & 0.477 & 0.393 & 0.344 & 0.500 \\
\quad multigraph prior & 0.784 & 0.683 & 0.450 & 0.393 & 0.345 & 0.504 \\
\quad multigraph prior, independent channels & 0.783 & 0.690 & 0.467 & 0.388 & 0.344 & 0.510 \\
\quad multigraph prior, heavy tailed channel count & 0.784 & 0.694 & 0.431 & 0.383 & 0.346 & 0.490 \\
\quad multigraph prior, roots from KernelSynth only & 0.789 & 0.685 & 0.465 & 0.408 & 0.349 & 0.519 \\
\addlinespace[1pt]
\multicolumn{7}{@{}l}{TimePFN added to KernelSynth and TSMixup} \\
\quad linear coregionalization & 0.783 & 0.690 & 0.472 & 0.399 & 0.342 & 0.494 \\
}
\FloatBarrier

%% file: appendix/a7_qualitative.tex
\subsection{Qualitative Examples}
\label{app:qualitative}
This section shows what our two deployed models produce on each benchmark of Section~\ref{sec:setup}, with the readouts of Appendix~\ref{app:metrics}. We use the two models that sit at the opposite ends of the tradeoff of Section~\ref{sec:results}: the frozen embeddings of classification, anomaly detection, and long horizon forecasting are read from the I-JEPA model, which gives the best embeddings, and the zero-shot forecasts are produced by the quantile head of the next latent prediction model ($\lambda=0.3$), which reaches the lowest CRPS of the study. The examples therefore illustrate the two sides of that tradeoff rather than a single model. Successes and failures are shown together, and the failures are chosen among the examples with the lowest scores.

\begin{figure}[!htbp]
  \centering
  \includegraphics[width=\textwidth]{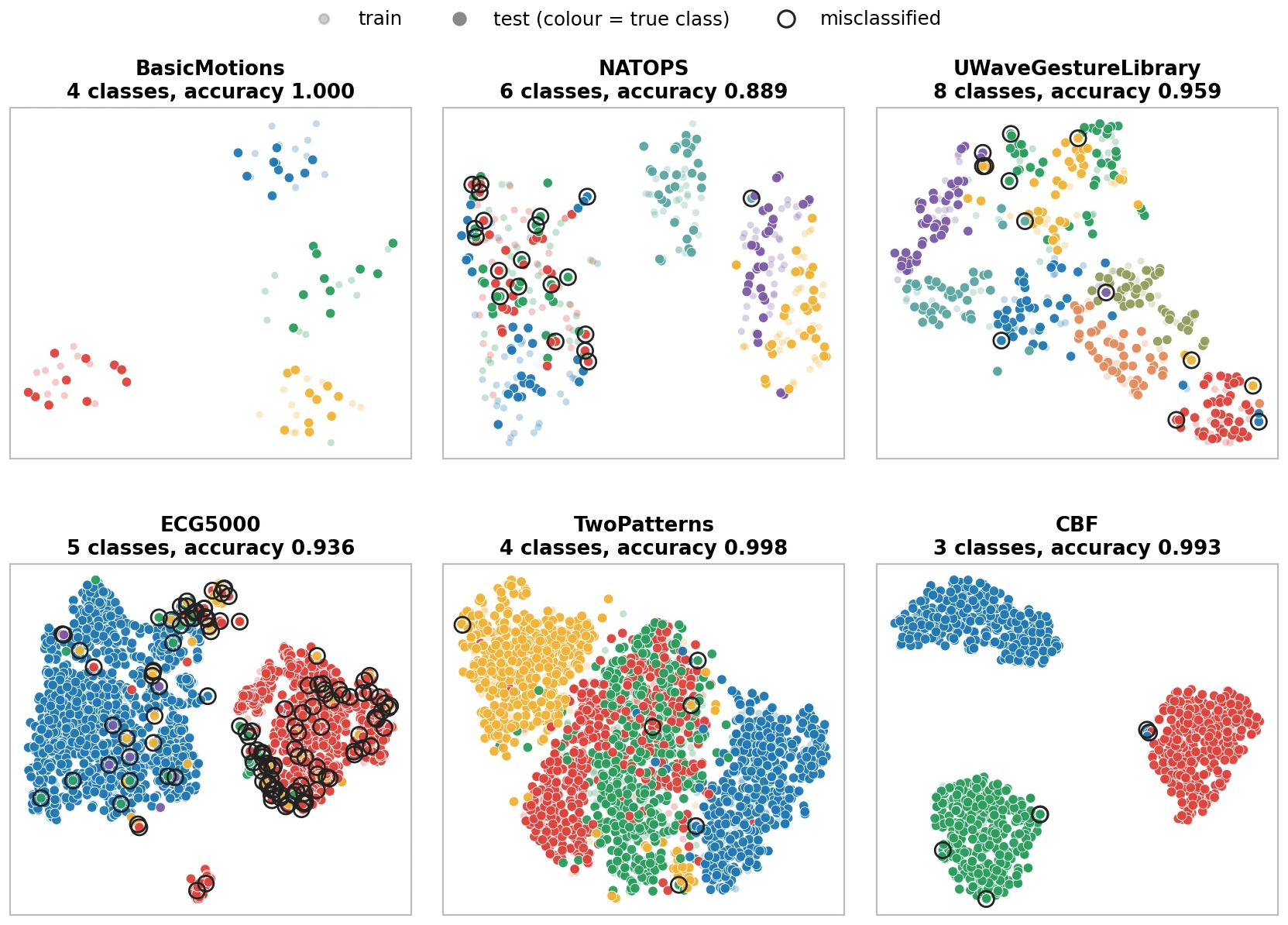}
  \caption{t-SNE of the frozen embeddings on three UEA datasets (top, channels concatenated) and three UCR datasets (bottom), with the accuracy of the logistic regression readout. Faint points are training series, solid points test series colored by their true class, and rings mark misclassified test series.}
  \label{fig:qual-tsne}
\end{figure}

\begin{figure}[!htbp]
  \centering
  \includegraphics[width=\textwidth]{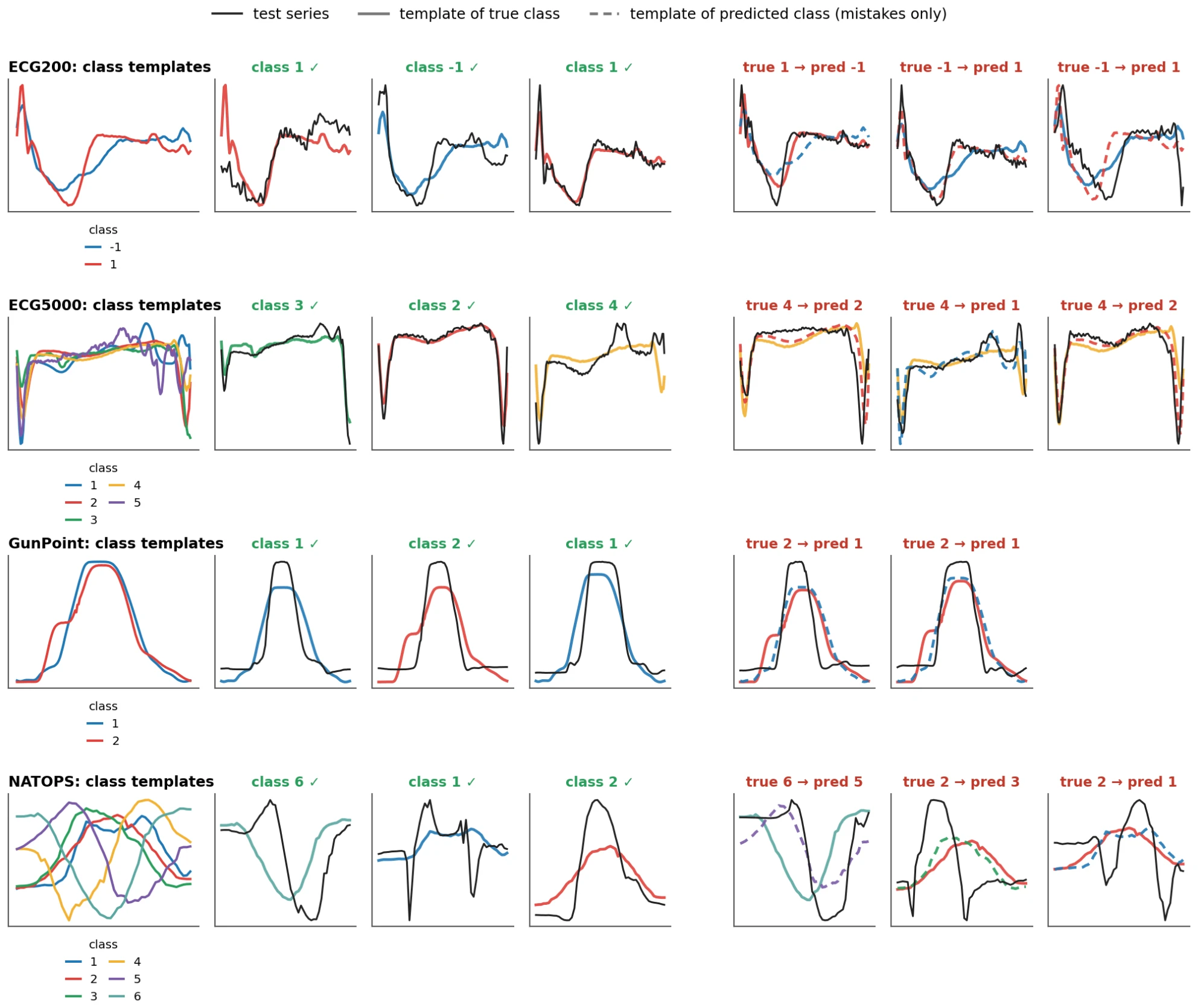}
  \caption{Test series (black) of ECG200, ECG5000, GunPoint, and NATOPS, against the template of their true class (solid). The left panel of each row shows the templates of all classes, the next three panels show correctly classified series, and the right panels show mistakes with the template of the predicted class (dashed). For NATOPS one channel is shown.}
  \label{fig:qual-cls}
\end{figure}

\paragraph{Classification.} Figure~\ref{fig:qual-tsne} projects the frozen embeddings of six datasets with t-SNE. Classes that the logistic regression separates well form separate clusters, and the misclassified test series lie where clusters overlap, as in the left group of NATOPS and between the two large clusters of ECG5000. Figure~\ref{fig:qual-cls} shows single series next to the template of their class, the mean training series of the class. The mistakes are series that resemble the template of the predicted class more than that of their own, as in GunPoint, where the two templates differ only in a small step before the peak.

\begin{figure}[!htbp]
  \centering
  \includegraphics[width=\textwidth,height=0.85\textheight,keepaspectratio]{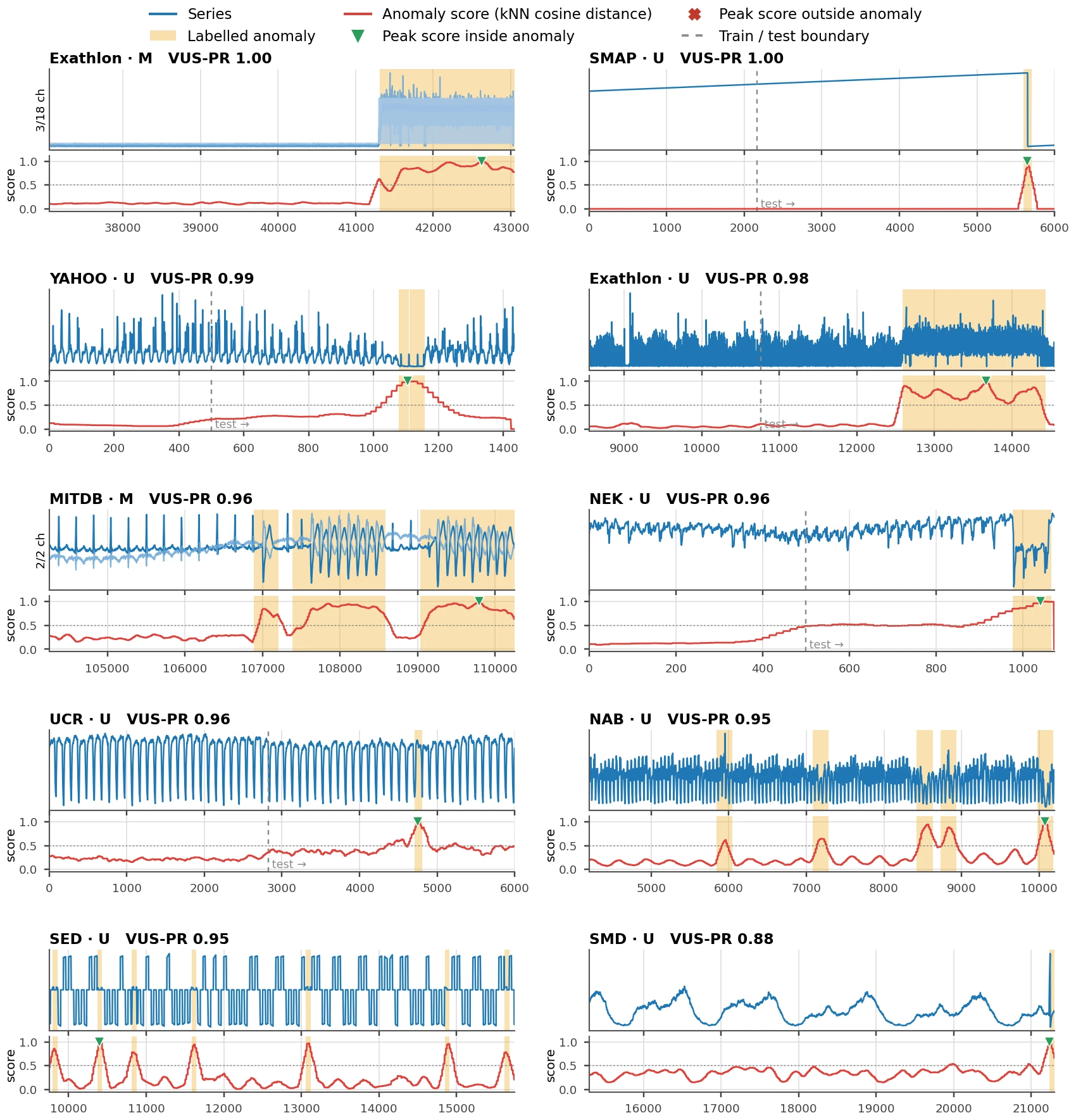}
  \caption{Series of TSB-AD-U (U) and TSB-AD-M (M) on which the scorer reaches a high VUS-PR. Each panel shows the series, with at most three channels for multivariate series, above the anomaly score, labeled anomalies shaded, and the train and test boundary dashed. A triangle marks a peak score inside an anomaly.}
  \label{fig:qual-ad-good}
\end{figure}

\begin{figure}[!htbp]
  \centering
  \includegraphics[width=\textwidth,height=0.85\textheight,keepaspectratio]{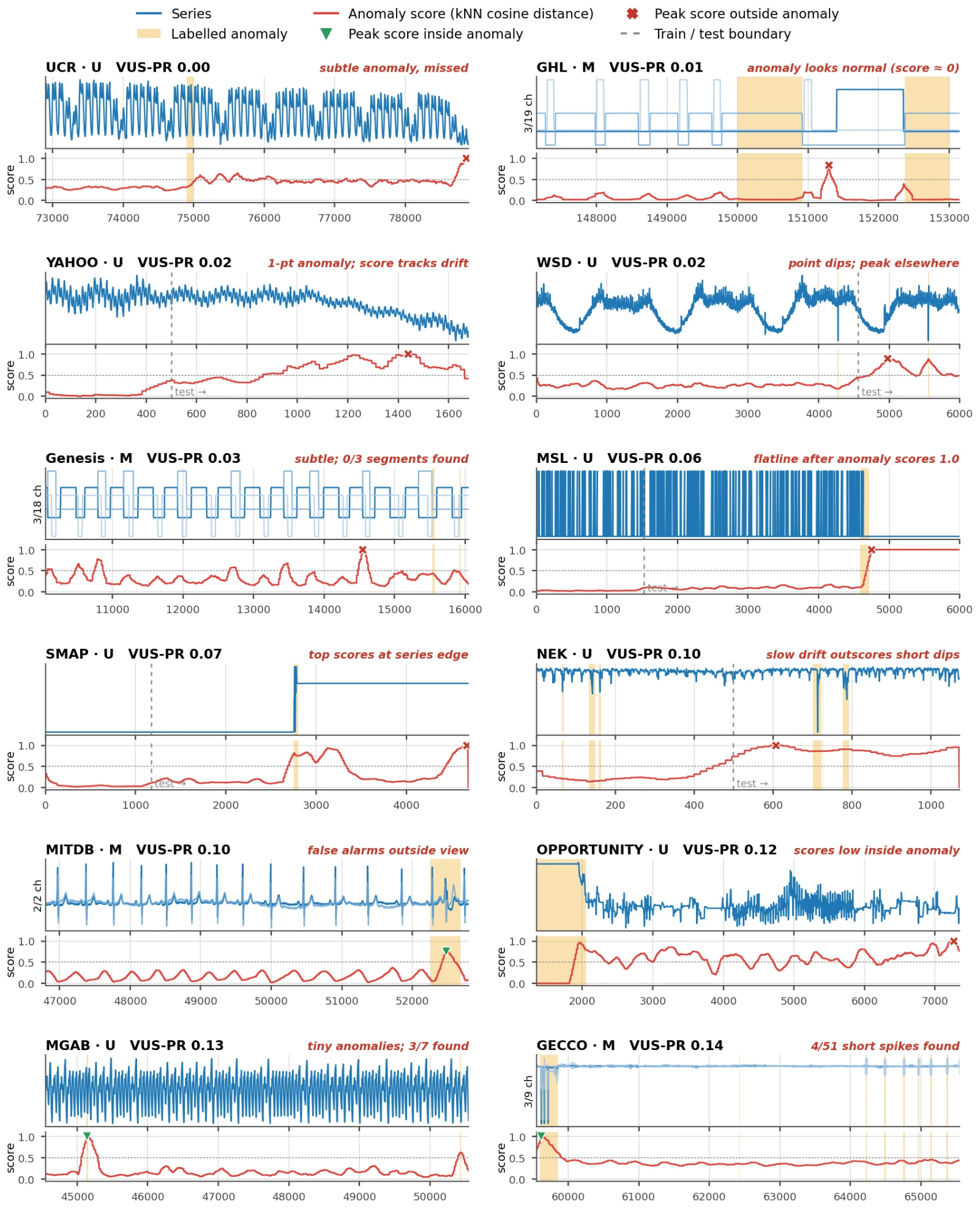}
  \caption{Series of TSB-AD on which the scorer has a VUS-PR of at most $0.14$, laid out as in Figure~\ref{fig:qual-ad-good}, with the reason for the failure above each panel. A cross marks a peak score outside every anomaly.}
  \label{fig:qual-ad-bad}
\end{figure}

\FloatBarrier
\paragraph{Anomaly detection.} Figures~\ref{fig:qual-ad-good} and~\ref{fig:qual-ad-bad} show series of TSB-AD with the anomaly score of the nearest neighbor scorer. Where the scorer succeeds, the anomaly changes the shape of the windows, through a change of regime, a level shift, or a distorted cycle. It fails when the anomaly is small relative to the window of 128 timesteps, such as a single point, when a slow drift moves the windows away from the reference windows of the training portion, and at the edges of a series, where the score can peak away from any anomaly.

\begin{figure}[!htbp]
  \centering
  \includegraphics[width=\textwidth,height=0.85\textheight,keepaspectratio]{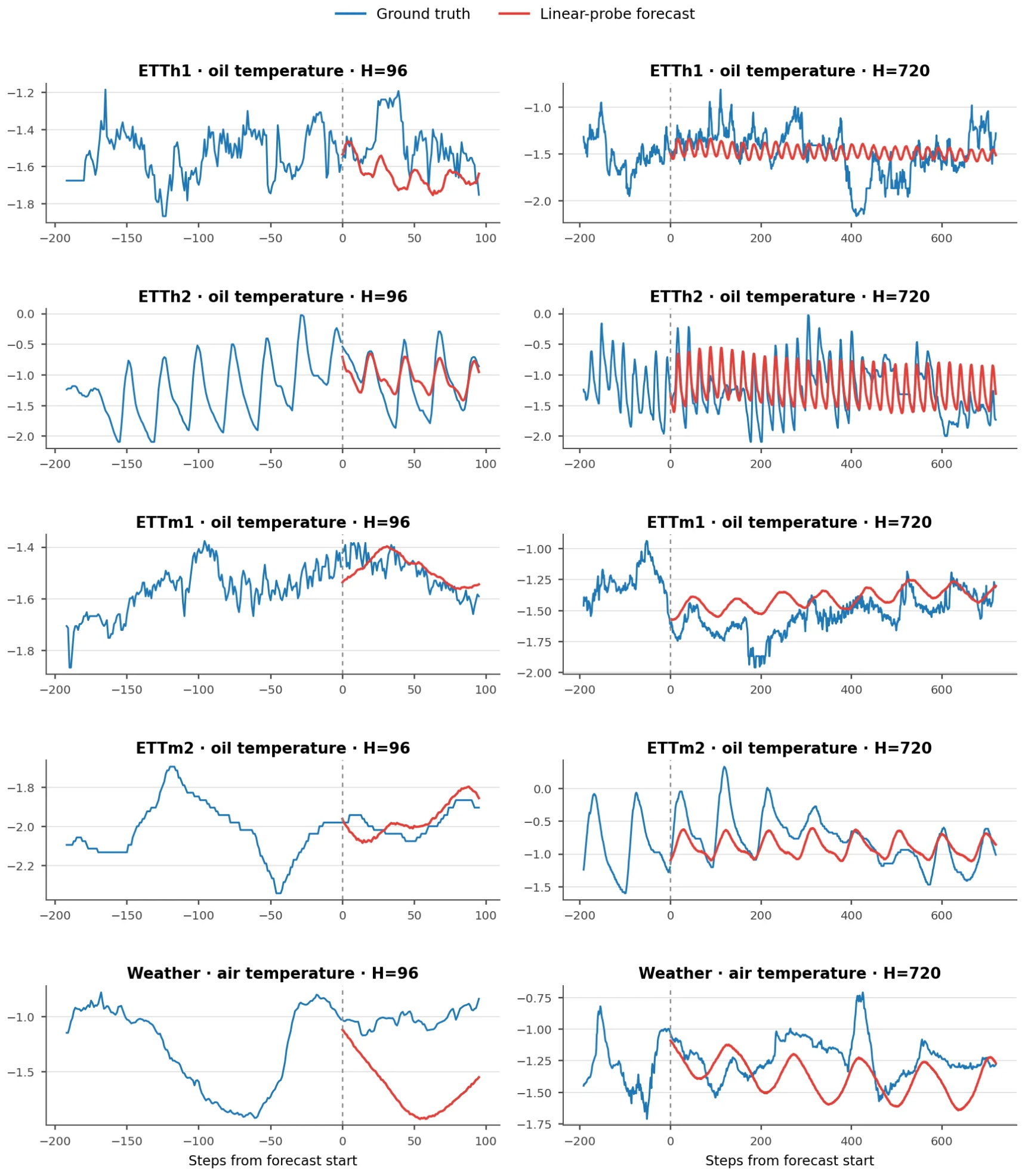}
  \caption{Forecasts of the linear readout (red) on the target channel of each long horizon dataset, oil temperature for ETT and air temperature for Weather, at horizons 96 (left) and 720 (right), in the standardized scale. The forecast starts at step 0.}
  \label{fig:qual-lh}
\end{figure}

\FloatBarrier
\paragraph{Long horizon forecasting.} Figure~\ref{fig:qual-lh} shows forecasts of the linear readout on the target channel of each dataset. At $H=96$ the readout follows the level and, for ETTh2, the daily cycle. At $H=720$ it mostly repeats one periodic pattern and cannot follow changes of level further ahead.

\begin{figure}[!htbp]
  \centering
  \includegraphics[width=\textwidth]{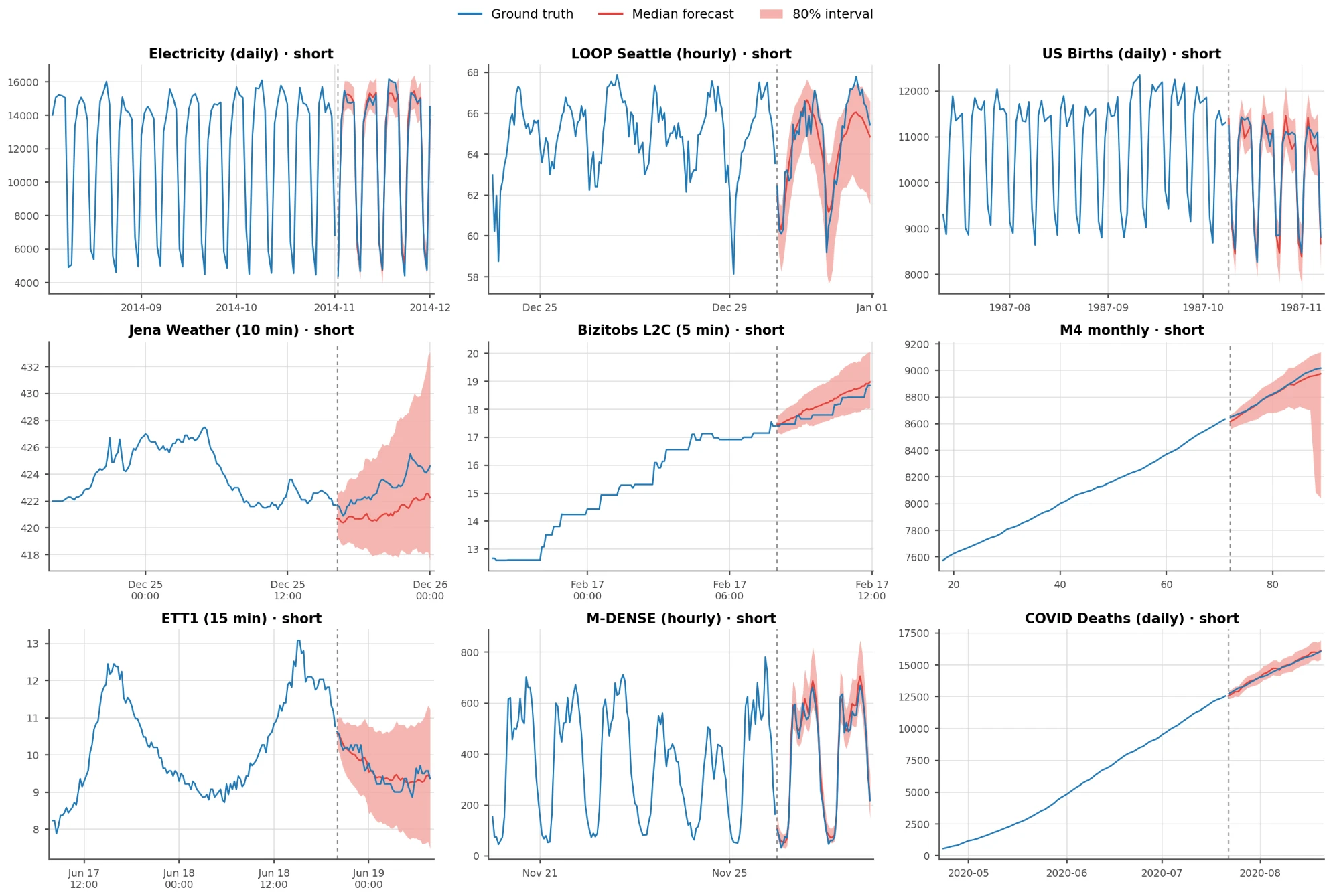}
  \caption{Zero-shot forecasts on short horizon configurations of GIFT-Eval: median (red) and 80\% interval (shaded) of the quantile head, against the ground truth (blue). The dashed line marks the start of the forecast.}
  \label{fig:qual-gift-good}
\end{figure}

\begin{figure}[!htbp]
  \centering
  \includegraphics[width=\textwidth]{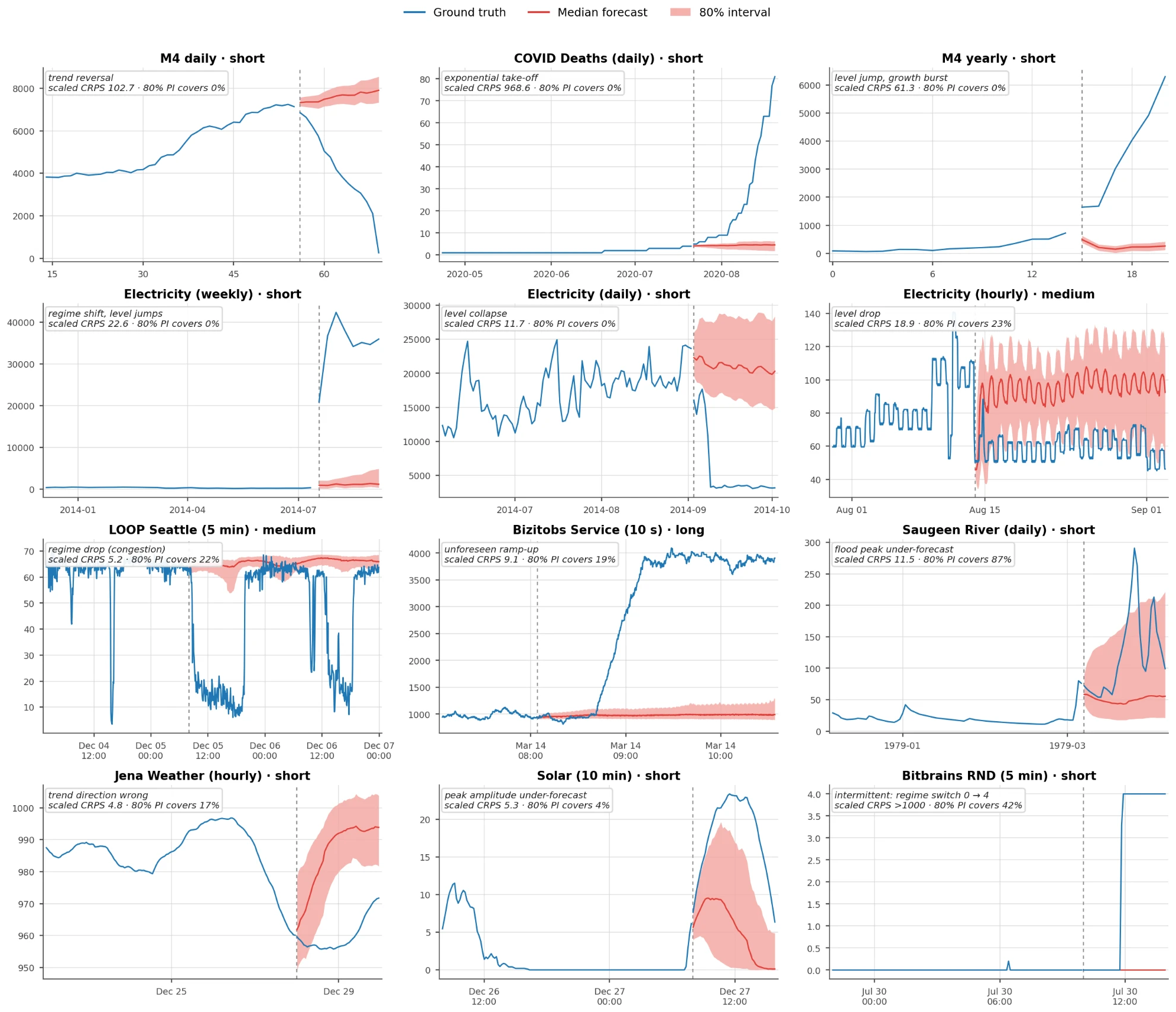}
  \caption{Zero-shot forecasts on GIFT-Eval with a high CRPS relative to seasonal naive (scaled CRPS), laid out as in Figure~\ref{fig:qual-gift-good}. Each panel names the failure and gives the scaled CRPS and the fraction of observed values inside the 80\% interval.}
  \label{fig:qual-gift-bad}
\end{figure}

\FloatBarrier
\paragraph{Zero-shot forecasting.} Figures~\ref{fig:qual-gift-good} and~\ref{fig:qual-gift-bad} show zero-shot forecasts on GIFT-Eval. The model follows seasonal patterns, trends, and step-like series, and widens its interval where the context is noisy. Its largest errors come from changes that the context does not announce, such as trend reversals, level jumps and collapses, and the onset of exponential growth, where the 80\% interval covers few or none of the observed values.

\FloatBarrier

%% file: appendix/a6_compute.tex
  \subsection{Compute and Reproducibility}
  \label{app:compute}
  \paragraph{Compute.} Every model is pretrained on 8 NVIDIA A100 GPUs (80\,GB) on one node with data parallel training in bfloat16 mixed precision for
  100{,}000 steps. The evaluation of one model includes the 97 zero-shot forecasting configurations of GIFT-Eval.

  \paragraph{Randomness.} The main runs use seed 42, which fixes the initialization and the order of the data. The base model of
  Appendix~\ref{app:metrics} is trained a second time with a different seed to gauge seed variation. The KernelSynth pool and the TSMixup sampler are generated with a fixed
  seed (42) and are shared by all runs. The readouts are deterministic for classification.

  \paragraph{Regularization.} Attention dropout is 0.01, and weight averaging is not used.

  \paragraph{Runs not reported.} Beyond the predictor variants of Appendix~\ref{app:variants}, we trained additional configurations that are not
  reported, such as early configurations and runs that diverged.